\documentclass[11pt,onecolumn,a4paper]{article}
\usepackage[utf8]{inputenc}
\usepackage[T1]{fontenc}
\usepackage[spanish,english]{babel}
\usepackage[margin=2.5cm]{geometry}
\usepackage{setspace}
\usepackage{amsmath}
\usepackage{amssymb}
\usepackage{graphicx}
\usepackage{booktabs}
\usepackage[numbers,sort&compress,square]{natbib}
\usepackage{xurl}
\usepackage[hidelinks]{hyperref}
\title{}
\author{}
\date{}
\begin{document}
\title{Explainable Pooled Hybrid Forecasting of Unemployment with Shapley Attributions and Phase-Plane Cycles}
\author{%
\begin{minipage}[t]{\dimexpr\textwidth-2\tabcolsep\relax}
\centering
Diego Alejandro Manrique-Cabezas$^{1,*}$, Guberney Mu\~{n}et\'{o}n-Santa$^{2}$,\\
and Andr\'{e}s Marino \'{A}lvarez-Meza$^{1}$\\[1ex]
\small
$^{1}$Laboratorio de Inteligencia Artificial (LIA-UNAL) and Signal Processing and Recognition Group, Universidad Nacional de Colombia, Sede Manizales, Manizales, Colombia\\
$^{2}$Instituto de Estudios Regionales (INER), Universidad de Antioquia, Medell\'{i}n, Colombia\\[1ex]
E-mails: \texttt{dimanriquec@unal.edu.co}, \texttt{guberney.muneton@udea.edu.co}, \texttt{amalvarezme@unal.edu.co}\\
$^{*}$Corresponding author: \texttt{dimanriquec@unal.edu.co}
\end{minipage}}
\maketitle
\begin{abstract}
Unemployment rates underpin policymakers' decisions.
Yet short seasonal series hinder joint accuracy and explanation.
We introduce a pooled seasonal autoregressive--neural hybrid (PSANH) forecaster that learns each economy's seasonality for accurate, explainable forecasts.
Its four components are: (i) data-driven starting levels for seasonality; (ii) a pooled hybrid forecaster; (iii) post-hoc lenses: Shapley shares per input group and Hamiltonian (rotation and damping) planes of observed cycles; and (iv) conformal intervals from past group errors.
Changes in 28 economies' unemployment (ILOSTAT, Eurostat) were scored against seven statistical, machine-learning and neural baselines, with interval coverage and a map (local biplot) of forecast explanations.
On 2023--2025, its four-quarter path error (0.399 percentage points) was lowest, though inseparable from a seasonal autoregressive model's or boosting's; intervals beyond one quarter were too wide.
Contributions plus a no-input forecast equal each forecast.
PSANH offers competitive one-year paths and a decomposable forecast.
\end{abstract}
\noindent\textbf{Keywords:} labour market; input attribution; local biplot; conformal prediction; LSTNet.

\section{Introduction}\label{sec:introduction}
The unemployment rate is a headline indicator of how well a labour market performs and whether an economy generates enough jobs for those who seek them. It also supports the formulation and evaluation of labour market policy, and its swings reveal periods of recession and subsequent recovery. Unemployment ranks among the most significant economic issues of many countries~\cite{kose2025hysteresis}. Worker flows into and out of unemployment shape its movements, and they differ across labour markets in the UK, the US and eight Latin American countries~\cite{simmons2022jobtransitions,aristizabal2024arepas}. One user is an employment agency: in Germany, the Federal Employment Agency began surveying its local agencies in 2008, with the original aim of an early warning system for the labour market~\cite{hutter2015indicator}. Such a user has to decide how much of next quarter's movement is seasonal and how much calls for action. Anticipating how the rate will move over the coming quarters is therefore the general need that motivates this work, an applied, use-inspired study of pooled forecasting of the quarterly unemployment rate of 28 economies, 22 of them European and Balkan, from 2000 where data are available.

Machine learning methods can improve the accuracy of forecasts of United States macroeconomic series~\cite{goulet2022macroforecasting}. These gains, however, often come from models that are reluctant to disclose how they reach a prediction~\cite{goulet2024randomforest}. A user of such a forecast cannot see how its inputs add up to it. Forecasting the unemployment rate for a panel of economies with forecasts that can be decomposed and checked therefore remains only partly resolved. Forecasting accuracy is a problem, since short national series hold little information on each economy and include pandemic quarters that distort the errors a model learns from. Structure is another, since the economies must be pooled to share what they have in common, while each keeps a stable seasonal profile and its observable cycles stay readable as Hamiltonian-based phase planes of rotation and damping. Attribution and uncertainty complete the list, since a forecast needs an exact split across its inputs and intervals whose calibration can be checked. A user asks how large the error is, how wide a margin to plan for, whether the movement is seasonal, which way its labour-market cycle is turning and which inputs carry the number. An adequate solution should therefore deliver five properties: accuracy by horizon, interval calibration, seasonal profile stability, observable-cycle phase planes and Shapley attribution.

Short national histories make it important to distinguish evidence for a forecasting method from evidence that the same method can forecast comparably across economies. A random forest led the comparison for forecasting the direction of the euro-area unemployment rate~\cite{gogas2021unemployment}. Deep forecasting networks address the coexistence of short and long patterns: LSTNet, a network for long- and short-term time series, improved short-term employment forecasts against the tested baselines in most United States sectors~\cite{nelsonarcher2025lstnet}. An aggregate direction and a short-term sector forecast do not establish accuracy by horizon for quarterly changes across economies. Hierarchical reconciliation imposes coherence among related series, as in the reconstruction of Colombian labour statistics from sources published at different resolutions~\cite{verajaramillo2025subnational}. Consistency across levels of aggregation, however, does not establish that an economy retains a stable seasonal profile when a forecaster pools the national series.

Where aggregation constraints do not describe a cycle, physics-structured learning offers another route: pseudo-Hamiltonian neural networks distinguish intrinsic dynamics from external forces in the demonstrated spring and tank systems~\cite{eidnes2023external}. Those demonstrations do not establish that such a structure can be identified from the observable labour series. Interpretation needs a different tool: Shapley additive explanations (SHAP) allocate importance to the inputs for a particular prediction~\cite{lundberg2017shap}. An attribution explains the model output without measuring the uncertainty around it. Some conformal methods for time series provide approximate marginal coverage under assumptions about error dependence~\cite{xu2023conformal}. Marginal coverage, however, does not establish calibration within each group of economies. In the work reviewed, these advances leave open whether the same forecasting design can deliver the five properties in one pipeline for a panel of short national series.

To address these limitations, this work introduces a pooled seasonal autoregressive--neural hybrid (PSANH) forecaster of unemployment. It averages an autoregressive model of each economy with one network that all economies share, an extension of the labour-market LSTNet described above. The proposal makes four contributions, which together address the five properties:
\begin{itemize}
\item Data-driven starting levels for seasonal profile stability: the profile of each economy starts from its own training data. Against a zero start, this lowered the whole-path error by 0.021 percentage points (pp) on the folds of 2012 to 2022 without 2020 and 2021, and on the folds of 2023 to 2025 the profiles learned from either start agree across seeds, with a correlation of at least 0.981.
\item Pooled hybrid forecaster for accuracy by horizon: the two forecasts enter with the same fixed weight, so no weight has to be estimated, and an economy without an autoregressive forecast keeps that of the network. On 2023 to 2025 it has the lowest mean absolute error of the eight forecasters compared, 0.300~pp at one quarter and 0.399~pp over the whole path.
\item Post-hoc economic lenses for phase planes of observable cycles and Shapley attribution: each forecast splits exactly into a baseline and the contributions of its input groups, a local biplot maps those contributions over whole paths, and phase planes show how the observed series rotate. Masking the group ranked first moves the one-quarter forecast 7.29 times as much as masking another one.
\item Group-conditional conformal prediction for interval calibration: widths follow the earlier errors of each horizon and group, and a band covers the whole path. The nominal 90\% intervals cover 94.9\% of the outcomes at one quarter and 97.6\% over all horizons.
\end{itemize}

PSANH is scored on held-out targets with annual rolling-origin folds, on a panel built from ILOSTAT and Eurostat data. It is compared with seven forecasters, from simple references and a seasonal autoregressive model per country, SARIMA~\cite{hyndman2008forecast}, to pooled LSTNet, at the next quarter and over the four-quarter path. The criteria are accuracy by horizon (mean absolute error), interval calibration (coverage), seasonal profile stability, observable-cycle phase planes and Shapley attribution with a local biplot~\cite{perezrosero2025biplots}. On 2023 to 2025, the error of PSANH was separated below those of pooled LSTNet and the ridge in both views, but not from SARIMA or gradient boosting, and the gain of the data start was not separated from zero. The group condition gave no gain in interval score, and the attributions of the pooled ridge led the deletion test of the group ranked first once every pooled forecaster was averaged with SARIMA. A forecast user thus receives accuracy stated against named benchmarks and a checkable attribution, beside a view of the labour-market cycle.

The remainder of this paper is organized as follows: Section~\ref{sec:related-work} reviews related work, and Section~\ref{sec:materials-and-methods} presents the methods. Section~\ref{sec:experimental-setup} describes the experiments, Section~\ref{sec:results-and-discussion} discusses the results, with example forecasts and accuracy first, then the seasonal levels, the intervals, the economic lenses of Section~\ref{sec:rd-lenses} and the reading by economy, and Section~\ref{sec:limitations} states limitations. Finally, Section~\ref{sec:conclusions} draws the concluding remarks.

\section{Related Work}\label{sec:related-work}
The review follows three open problems in order: accurate forecasts from short national series and the data behind them, structure that pools series and constrains learned dynamics, and input attribution and uncertainty statements that users can check. Each problem is traced through the families of work that attacked it.

Work on unemployment has travelled from describing the labour market to forecasting it. Descriptive studies follow worker flows, and in the UK and the US separations and falls in job finding drove the inflows into unemployment during recessions~\cite{simmons2022jobtransitions}. In six Latin American countries, a flow study of the pandemic found that the partial recovery in employment was led by informal jobs~\cite{maurizio2023informality}. Persistence studies ask whether shocks leave lasting marks on the rate, as in the Baltic countries~\cite{kose2025hysteresis}. Forecasting then turned to machine learning; in one macroeconomic setting, a random forest predicted the sharp rise in unemployment of the Great Recession~\cite{goulet2024randomforest}. Later strands attended to the data behind forecasts, to the structure of what is forecast, to the physical structure that constrains learned dynamics, and to the uncertainty that accompanies a forecast. The closest antecedent of the flow inputs used here forecasts unemployment from inflow and outflow rates in a two-state model, and it improved on professional forecasts, with especially large gains one year ahead in the European economies among the six studied~\cite{barnichon2016forecasting}. Here, in contrast, flows are optional masked inputs among nine input groups of one network pooled over 28 economies, and the flow source used covers no Latin American economy. What these studies leave aside is how to forecast a panel of economies on a common footing.
Machine learning reached unemployment forecasting through decision trees, random forests and support vector machines applied to the euro-area rate, among which the random forest outperformed the other models~\cite{gogas2021unemployment}. In macroeconomic forecasting experiments, the gains of nonlinear methods are associated with high macroeconomic uncertainty and financial stress~\cite{goulet2022macroforecasting}. The euro-area study, however, forecasts the direction of the rate and treats the area as a whole.

For the United States rate, Montgomery et al.\ compared linear and nonlinear time series models and measured their performance separately in expansions and contractions~\cite{montgomery1998forecasting}. The same study added first-time claims for jobless benefits to vector models as an early signal, and set its forecasts beside those of the Survey of Professional Forecasters. A later review finds the evidence on the best model inconclusive, since it varies with the country, the period and the horizon~\cite{petropoulos2022forecasting}. It also reports Proietti's finding that linear models with higher persistence perform significantly better. The comparison of Montgomery et al.\ covers the unemployment rate of one country, the United States.

Deep networks such as LSTNet took up series that blend slow and fast regularities, a regime in which classical autoregressive models may break down~\cite{lai2017lstnet}. LSTNet combines a convolutional network that extracts short-term dependency patterns among variables with a recurrent one that discovers long-term patterns. It also keeps a classical autoregressive component that corrects the insensitivity of the network to the scale of its inputs. Applied to labour data of the United States, the architecture forecast short-term employment changes and outperformed baseline models across most sectors~\cite{nelsonarcher2025lstnet}. For Colombian unemployment, a framework paired a Gaussian process regressor with a kernel analysis of which features matter, to predict the rate~\cite{perezrosero2025biplots}. Labour markets in eight Latin American countries differ in unemployment, informality and transition probabilities, and country-specific parameters matter for simulating their aggregate outcomes~\cite{aristizabal2024arepas}. Even so, the authors of the labour-market LSTNet name interpretability and generalization as directions still to improve.

Rather than one model per series, a single model can learn from many series simultaneously, with parameters estimated over all of them~\cite{hewamalage2021recurrent}. The same empirical study found that recurrent networks could model seasonality directly if the series shared homogeneous seasonal patterns, and recommended removing the season first otherwise. The winner of the M4 forecasting competition mixed exponential smoothing with recurrent networks: the initial seasonal components belong to each series and are fitted together with network weights learned across many series~\cite{smyl2020hybrid}. Forecasts can also be combined instead of chosen: according to the review cited above, after nearly fifty years the evidence that statistical combinations improve accuracy is near unanimous. That review places the future in combining statistical and machine-learning forecasts. PSANH brings these ideas together: a pooled network keeps the season of each economy inside the model, and its average with a national seasonal model still admits an exact attribution by input group. It departs from the M4 winner in three ways: its seasonal levels start from ridge residuals of the training data, the economies of a group share a seasonal pattern, and the seasonal model is fitted separately from the network. The review still finds that combined forecasts have to become easier to interpret and to act on.

The vintage of the data matters as well, since in DSGE models of the US and the euro area revisions are a central determinant of predictive accuracy~\cite{capek2025realtime}. Estimating a vector autoregression jointly with a model of data revisions generally improved density forecasts over conventional practice~\cite{clements2022bvar}. Turbulent periods add to the difficulty: during the COVID-19 pandemic standard models for European macroeconomic forecasting became outdated and their forecasting performance deteriorated rapidly~\cite{barbaglia2022nowcasting}. In simulations, a mixed-frequency vector autoregression with time-varying parameters was well suited to estimating missing monthly observations while parameters drift~\cite{heinrich2025mixedfrequency}. What neither the learned models nor the vintages of their data settle is how to forecast comparably across economies with short national series.

Where models of single series meet the limits above, pooling across related series is the premise of hierarchical forecasting, which asks for predictions at several levels of aggregation over a natural group structure~\cite{olivares2021poisson}. A deep network can produce reconciled forecasts directly, by imposing the reconciliation at training time through a customized loss function~\cite{mancuso2020hierarchical}. The probabilistic model proposed under that premise guarantees coherence by construction and offers simple rules for aggregating the predictive distributions. The caveat is that the accurate and coherent forecasts of the probabilistic model are claimed for series whose hierarchical information is reliable.

Other designs bring the hierarchy into the forecasting step itself, since earlier methods integrated hierarchical information only in the reconciliation step~\cite{zhou2023sloth}. In labour data, a framework reconstructed monthly series of the labour market for the Colombian territories, with hierarchical reconciliation under exact accounting identities among its steps~\cite{verajaramillo2025subnational}. That reconstruction covers the 33 Colombian territories of a single country, so a comparison across economies lies outside its scope.

Structure can also come from physics rather than from aggregation constraints. Stable port-Hamiltonian neural networks, for instance, build in energy conservation and dissipation and keep the learned dynamics globally stable in the Lyapunov sense~\cite{roth2025stable}. Pseudo-Hamiltonian networks generalize that formulation and learn external forces; their separation from internal forces is facilitated when the forces depend on the state~\cite{eidnes2023external}. The numerical demonstrations of the pseudo-Hamiltonian formulation come from a mass attached to a spring under damping and forcing, and from a tank system.

Learning such structure from observed series raises the question of what the data identify. Forecasting dissipative dynamics from positions alone, a port-Hamiltonian architecture achieved the best long-horizon forecasting among its competitive baselines over benchmarks drawn from mechanics, electronics, molecules, heat, gravitation and ecology~\cite{bhardwaj2026phast}. Latent identification places a linear port-Hamiltonian system in a low-dimensional space learned by an autoencoder, so the port-Hamiltonian properties hold by construction~\cite{rettberg2024latent}. For linear passive systems, port-Hamiltonian representations are typically far from unique, with degrees of freedom related to a linear matrix inequality~\cite{beattie2018robust}. The position-only study adds that, without anchors, identifying dissipative systems is fundamentally ill-posed because of gauge freedom. In the work reviewed, whether the structure imposed by pooling constraints or by physics suits the labour series at hand is still open.

Whatever structure a forecaster imposes, users still need to know why a forecast moves, and explaining which inputs drive it is a way to meet that need. Shapley values underlie a unified framework in which every feature receives an importance score for one given prediction~\cite{lundberg2017shap}. The framework identifies a class of additive feature importance measures in which a unique solution has a set of desirable properties. Grouping the features and computing Shapley values for the groups makes exact computation practically feasible and simplifies their presentation~\cite{jullum2021groupshapley}. On synthetic data, clustering cases in the space of their attribution values recovered the true subgroups better than clustering in the space of the raw features~\cite{zheng2026clustering}. Shapley values can, however, rank a feature that provably plays no role in a prediction above one that provably does~\cite{huang2023shapley}. Given complexity results, the same analysis deems efficient algorithms for rigorous feature attribution unlikely at best for some restricted classes of classifiers.

Interpretability can also be built into the forecaster instead of being added afterwards. A neural Phillips curve gives inflation forecasts an economic reading through a final layer whose components are interpreted as latent states~\cite{goulet2022phillips}. The random forest that predicted the Great Recession is directly interpretable through its time-varying parameters, unlike most machine-learning methods. The Colombian framework described above used local biplots with its Gaussian process regressor to keep samples and features interpretable, and it places the input variables themselves on the biplot. Here, in contrast, the embedded points are exact attributions of four-quarter forecast paths, so that each arrow is an input group. The evidence for that framework comes from the Colombian unemployment rate, a single national series.

A forecast also needs a statement of how far it can be trusted. Conformal prediction is a sound and general route to uncertainty quantification, yet it presumes exchangeable observations and so leaves time series out~\cite{zaffran2022adaptive}. A wrapper around bootstrap ensembles produces sequential prediction intervals without requiring data exchangeability~\cite{xu2023conformal}. Its intervals reach approximately valid marginal coverage in finite samples. That guarantee is marginal, and it requires the errors of the series to be strongly mixing.

Where intervals assume exchangeable data, adaptive conformal inference drops that assumption and holds whatever process generated the data~\cite{gibbs2021adaptive}. It treats the shift of the distribution as a learning task over one parameter that has to be re-estimated continuously. A later procedure tunes that step size over time, so that it adapts to the size and type of the shift without knowing its rate of change~\cite{gibbs2022distributionshift}. Weighted quantiles bring robustness against distribution drift, with substantially less loss of coverage when exchangeability is violated~\cite{barber2023conformal}. The guarantee of adaptive conformal inference concerns the frequency of coverage over long stretches of time. In these families, how explanations and coverage guarantees behave on labour-market forecasts under shift remains unmeasured.

The families reviewed leave open the fronts traced above, each at a different point of the forecasting chain. A front asks how to forecast comparably across economies whose national series are short and whose data are revised. A further front asks how to pool the economies so that each keeps a stable seasonal profile and cycles that remain readable. The last front asks how to attribute a forecast to its inputs and how to calibrate its intervals so that their coverage can be checked. The proposed PSANH takes up these fronts within a single pipeline, with a network shared by the economies, exact attributions, cycle readings fitted to the data and intervals calibrated on earlier folds.

Table~\ref{tab:rw-synthesis} maps the scope of twelve representative works over a labour-market target, the application PSANH is built for, and five further properties: a panel of series, an in-model seasonal profile, Shapley attribution, the observed cycle and interval coverage. These follow the user's questions listed in the introduction, with the panel bearing on the size of the error. Earlier works pursued other aims, so the table maps scope and does not score them, and its last row states what this work reports on each.

\begin{table}[t]
\centering
\footnotesize
\setlength{\tabcolsep}{3pt}
\caption{Scope of representative works of each family over six properties; the last row is this work.}
\label{tab:rw-synthesis}
\vspace{4pt}
\begin{tabular}{@{}lp{153pt}cccccc@{}}
\toprule
Family & Work & Labour & Panel & Seasonal & Shapley & Cycle & Cover \\
\midrule
Forecasting & Directional forecast of the euro-area rate~\cite{gogas2021unemployment} & \checkmark & -- & -- & -- & -- & -- \\
 & Labour-market LSTNet~\cite{nelsonarcher2025lstnet} & \checkmark & \checkmark & -- & -- & -- & -- \\
 & Macroeconomic random forest~\cite{goulet2024randomforest} & \checkmark & -- & -- & -- & -- & -- \\
 & Stock-flow model~\cite{barnichon2016forecasting} & \checkmark & -- & -- & -- & -- & -- \\
Vintages & Vector autoregression with revision model~\cite{clements2022bvar} & -- & -- & -- & -- & -- & -- \\
Hierarchical & Deep Poisson mixture network~\cite{olivares2021poisson} & -- & \checkmark & -- & -- & -- & -- \\
 & Subnational reconstruction~\cite{verajaramillo2025subnational} & \checkmark & \checkmark & -- & -- & -- & -- \\
Port-Hamiltonian & Stable port-Hamiltonian network~\cite{roth2025stable} & -- & -- & -- & -- & \checkmark & -- \\
 & Pseudo-Hamiltonian network~\cite{eidnes2023external} & -- & -- & -- & -- & \checkmark & -- \\
Shapley & SHAP~\cite{lundberg2017shap} & -- & -- & -- & \checkmark & -- & -- \\
Conformal & Bootstrap-ensemble intervals~\cite{xu2023conformal} & -- & -- & -- & -- & -- & \checkmark \\
 & Adaptive conformal inference~\cite{gibbs2021adaptive} & -- & -- & -- & -- & -- & \checkmark \\
\midrule
Proposal & PSANH (this work) & \checkmark & \checkmark & \checkmark & \checkmark & post hoc & nominal \\
\bottomrule
\end{tabular}
\par\smallskip\raggedright{\textit{Note:} \checkmark{}: property the work reports; --: one it does not, a different aim and not a shortcoming. SHAP: Shapley additive explanations; Panel: units modelled jointly; Seasonal: in-model profile; Cycle: rotation, damping or dissipation; Cover: interval coverage, nominal 90\% by group here, without a guarantee.}
\end{table}

\section{Materials and Methods}\label{sec:materials-and-methods}
This section opens with the problem setup and continues, in this order, with a pooled hybrid with in-model seasonality, the post-hoc economic lenses and the calibrated prediction intervals. The contributions of PSANH close the section, each in its own subsection.
\subsection{Problem setup}

Let $c\in\{1,\dots,C\}$ index the economies, $o\in\mathbb{Z}$ index the quarters and $u_{c,o}\in\mathbb{R}$ denote the unemployment rate of economy $c$ in quarter $o$, called the origin, and let $h\in\{1,\dots,H\}$ index the horizon, with $H$ the longest horizon. The panel has $C=28$ economies, forecast one to four quarters ahead. The forecast target is the change in the unemployment rate between the origin and the target quarter:
\begin{equation}
y_{c,o,h}=u_{c,o+h}-u_{c,o},
\label{eq:target}
\end{equation}
where $y_{c,o,h}\in\mathbb{R}$ is the change of economy $c$ over $h$ quarters from origin $o$.

Let $\mathbf{X}_{c,o}\in\mathbb{R}^{T\times F}$ denote the input window of economy $c$ at origin $o$ over $T$ quarters, whose $F$ channels hold the inputs, with missing entries blanked, and the masks that flag them, and let $\tilde{\mathbf{X}}_{c,o}\in\mathbb{R}^{T\times F}$ be its version standardized on the training data. In this work $T=8$, so the window spans eight quarters and carries missing-input masks. Let $\mathbf{u}_{c,o}=(u_{c,o-L+1},\dots,u_{c,o})^{\top}\in\mathbb{R}^{L}$ hold the last $L$ unemployment rates of that window and $\tilde{\mathbf{u}}_{c,o}\in\mathbb{R}^{L}$ their standardized version, which feeds the linear part of the forecaster.

The formal goal is one network shared by all economies that maps the window and the identity of the economy to the changes at every horizon. Writing $f_{\boldsymbol{\theta},h}:\mathbb{R}^{T\times F}\times\{1,\dots,C\}\to\mathbb{R}$ for the output of that network at horizon $h$ with learnable parameters $\boldsymbol{\theta}\in\mathbb{R}^{d_{\theta}}$, $d_{\theta}$ being their number, and $\mathcal{I}$ for the set of cells $(c,o,h)$ with an observed target in Equation~\ref{eq:target}, the estimator solves:
\begin{equation}
\boldsymbol{\theta}^{*}=\arg\min_{\boldsymbol{\theta}}\ \frac{1}{|\mathcal{I}|}\sum_{(c,o,h)\in\mathcal{I}}\big(y_{c,o,h}-\hat{y}^{\mathrm{net}}_{c,o,h}\big)^{2},\qquad \hat{y}^{\mathrm{net}}_{c,o,h}=f_{\boldsymbol{\theta},h}\big(\tilde{\mathbf{X}}_{c,o},c\big),
\label{eq:goal}
\end{equation}
where $\hat{y}^{\mathrm{net}}_{c,o,h}\in\mathbb{R}$ is the network's forecast of $y_{c,o,h}$ and $|\mathcal{I}|$ the number of observed cells.

\subsection{A pooled hybrid with in-model seasonality}

The forecaster combines borrowed pieces whose symbols are declared before any equation. Let $d_{\mathrm{cv}}$ denote the number of convolution channels, $K$ the width of the convolution along the quarters, $d_{\mathrm{rc}}$ the number of units of each recurrent layer and $p$ the skip length in quarters, with $T$ a multiple of $p$. Next, $\mathcal{G}$ denotes the set of regional groups, $g(c)\in\mathcal{G}$ the group of economy $c$, $d_{\mathrm{eg}}$ the size of the group embedding, and $\operatorname{qtr}(o)\in\{1,2,3,4\}$ the quarter of the year of quarter $o$.

LSTNet \cite{lai2017lstnet} opens with a convolution along the time axis, without pooling, that extracts short-term patterns and local dependencies among the variables. The convolved states of an economy at origin $o$ are:
\begin{equation}
\mathbf{W}_{c,o}=\operatorname{ReLU}\big(\operatorname{Conv}_{K}(\tilde{\mathbf{X}}_{c,o})\big),
\label{eq:conv}
\end{equation}
where $\mathbf{W}_{c,o}=[\mathbf{w}_{1},\dots,\mathbf{w}_{T}]^{\top}\in\mathbb{R}^{T\times d_{\mathrm{cv}}}$ stacks the states, $\operatorname{Conv}_{K}$ is a convolution of width $K$ along the quarters with $d_{\mathrm{cv}}$ channels and null padding split equally between the ends of the window, which keeps the output $T$ quarters long, and $\operatorname{ReLU}(x)=\max(0,x)$ acts elementwise.

The output of that convolution feeds a recurrent component and a recurrent-skip component of LSTNet. The skip component adds links between hidden cells that sit in the same phase of adjacent periods. In PSANH, the recurrence links states four quarters apart, so that $p=4$ on this window. With $\mathbf{w}_{t}$ the $t$-th row of $\mathbf{W}_{c,o}$ in Equation~\ref{eq:conv}, $\operatorname{GRU}$ a gated recurrent layer of $d_{\mathrm{rc}}$ units read at its last state and $\operatorname{GRU}'$ a skip layer with its own weights, the neural part is:
\begin{equation}
\begin{aligned}
\mathbf{r}^{\mathrm{R}}&=\operatorname{GRU}(\mathbf{w}_{1},\dots,\mathbf{w}_{T}),\qquad
\mathbf{r}^{\mathrm{S}}_{m}=\operatorname{GRU}'(\mathbf{w}_{m},\mathbf{w}_{m+p},\dots,\mathbf{w}_{m+T-p}),\quad m=1,\dots,p,\\
\operatorname{Core}(\tilde{\mathbf{X}}_{c,o})&=\big[\mathbf{r}^{\mathrm{R}};\,\mathbf{r}^{\mathrm{S}}_{1};\,\dots;\,\mathbf{r}^{\mathrm{S}}_{p}\big]\in\mathbb{R}^{(p+1)d_{\mathrm{rc}}},
\end{aligned}
\label{eq:core}
\end{equation}
where $\mathbf{r}^{\mathrm{R}}\in\mathbb{R}^{d_{\mathrm{rc}}}$ is the state of the recurrent layer, $\mathbf{r}^{\mathrm{S}}_{m}\in\mathbb{R}^{d_{\mathrm{rc}}}$ the state of the skip layer on the sequence that starts at quarter $m$, and $[\cdot\,;\cdot]$ vertical concatenation.

To keep the output sensitive to the scale of its inputs, LSTNet splits its prediction into a linear autoregressive part, in the spirit of a highway, and a nonlinear part that carries the recurring patterns. The prediction adds the linear part to a dense read-out of the neural part in Equation~\ref{eq:core}:
\begin{equation}
\hat{y}^{\mathrm{LST}}_{c,o,h}=\mathbf{a}_{h}^{\top}\tilde{\mathbf{u}}_{c,o}+\mathbf{v}_{h}^{\top}\operatorname{Core}(\tilde{\mathbf{X}}_{c,o})+b_{h},
\label{eq:lst}
\end{equation}
where $\mathbf{a}_{h}\in\mathbb{R}^{L}$ are autoregressive weights, $\mathbf{v}_{h}\in\mathbb{R}^{(p+1)d_{\mathrm{rc}}}$ is the dense head, $b_{h}\in\mathbb{R}$ is a bias and $\hat{y}^{\mathrm{LST}}_{c,o,h}\in\mathbb{R}$ is the prediction of the borrowed network.

The pooled network adds a group embedding and an in-model seasonal term to a linear skip and a neural core. With $\mathbf{1}_{c}\in\{0,1\}^{C}$ and $\mathbf{1}_{g}\in\{0,1\}^{|\mathcal{G}|}$ the indicator vectors of an economy and of its group, the embedding of a group is a row of a trainable matrix:
\begin{equation}
\boldsymbol{\varepsilon}_{g}=(\mathbf{E}^{\mathrm{g}})^{\top}\mathbf{1}_{g},
\label{eq:embed}
\end{equation}
where $\mathbf{E}^{\mathrm{g}}\in\mathbb{R}^{|\mathcal{G}|\times d_{\mathrm{eg}}}$ is the embedding matrix and $\boldsymbol{\varepsilon}_{g}\in\mathbb{R}^{d_{\mathrm{eg}}}$ is the group embedding.

Country seasonality is learned inside the model through a seasonal term. Let $\mathbf{S}_{c}=(S_{c,1},\dots,S_{c,4})^{\top}\in\mathbb{R}^{4}$ collect the learnable seasonal levels of economy $c$; the seasonal shift of a forecast is the difference between the level of the target quarter and that of the origin:
\begin{equation}
s_{c,o,h}=S_{c,\operatorname{qtr}(o+h)}-S_{c,\operatorname{qtr}(o)},
\label{eq:season}
\end{equation}
where $s_{c,o,h}\in\mathbb{R}$ is the shift added to the forecast of economy $c$.

The prediction in Equation~\ref{eq:lst} and the group embedding in Equation~\ref{eq:embed} join the seasonal shift as the quantities that the proposal combines into the network $f_{\boldsymbol{\theta},h}$ of Equation~\ref{eq:goal}. The proposal takes as its motivation that pooled networks under-learn strong country-specific seasonality when their seasonal parameters start from zero. Earlier work reports that recurrent networks are weak in modelling seasonality on their own when the series do not share homogeneous seasonal patterns, and recommends a deseasonalization step~\cite{hewamalage2021recurrent}; the premise about a zero start is tested here only through the comparison of seasonal starts. That concern bears on the seasonal levels of Equation~\ref{eq:season}, which the proposal modifies. It also replaces the highway of the borrowed network, which reads only the most recent rates, by a skip that reads the whole window.

\subsection{Post-hoc economic lenses}

Let $N$ denote the set of input groups of the forecaster, $\mathcal{B}\subseteq N$ a coalition of input groups and $\nu(\mathcal{B})\in\mathbb{R}$ the forecast produced by the coalition.

In SHAP \cite{lundberg2017shap}, a feature set is kept while the remaining features are given missing values, which fixes the simplified input of a coalition. The attribution of input group $j$ is its Shapley value for that coalition value, the only additive attribution that meets the desirable properties of SHAP, and the attributions add up to the full forecast net of the empty coalition:
\begin{equation}
\varphi_{j}=\sum_{\mathcal{B}\subseteq N\setminus\{j\}}\frac{|\mathcal{B}|!\,(|N|-|\mathcal{B}|-1)!}{|N|!}\Big(\nu(\mathcal{B}\cup\{j\})-\nu(\mathcal{B})\Big),\qquad \sum_{j\in N}\varphi_{j}=\nu(N)-\nu(\emptyset),
\label{eq:shap}
\end{equation}
where $\varphi_{j}\in\mathbb{R}$ is the attribution of group $j$, the fraction weights a coalition by the share of orderings in which it precedes $j$, and $\nu(\emptyset)$ is the forecast with every input group missing.

Let $\mathbf{z}_{c,k}\in\mathbb{R}^{2}$ denote the pair of observable series of economy $c$ at step $k\in\mathbb{Z}$, the step counting quarters, so that $k=o$ at origin $o$, standardized within the economy. The pooled fit of a damped planar system, with its eigenvalues, is:
\begin{equation}
\mathbf{z}_{c,k+1}-\mathbf{z}_{c,k}=\mathbf{A}\,\mathbf{z}_{c,k}+\boldsymbol{\eta}_{c,k},\qquad \lambda(\mathbf{A})=-\delta\pm i\,\omega,
\label{eq:phase}
\end{equation}
where $\mathbf{A}\in\mathbb{R}^{2\times 2}$ is the transition matrix shared by the economies, $\boldsymbol{\eta}_{c,k}\in\mathbb{R}^{2}$ is the residual, $\lambda(\mathbf{A})\in\mathbb{C}$ denotes its eigenvalues, $\delta\in\mathbb{R}$ is the decay, $\omega\in\mathbb{R}_{\geq 0}$ the angular frequency and $i$ the imaginary unit.

In a port-Hamiltonian system \cite{roth2025stable}, a skew-symmetric structure matrix carries the conservative flux and a symmetric positive semidefinite dissipation matrix carries the energy losses. The transition matrix of Equation~\ref{eq:phase} splits into these parts:
\begin{equation}
\mathbf{A}=\mathbf{J}-\mathbf{R},\qquad \mathbf{J}=\tfrac{1}{2}\big(\mathbf{A}-\mathbf{A}^{\top}\big),\qquad \mathbf{R}=-\tfrac{1}{2}\big(\mathbf{A}+\mathbf{A}^{\top}\big),
\label{eq:ph}
\end{equation}
where $\mathbf{J}\in\mathbb{R}^{2\times 2}$ is the skew-symmetric part, $\mathbf{R}\in\mathbb{R}^{2\times 2}$ is the dissipation matrix, the symmetric part with its sign reversed, and the energy is $\tfrac{1}{2}\lVert\mathbf{z}_{c,k}\rVert_{2}^{2}$. Each phase plane of an observable pair is summarized by the invariant eigenvalues of its transition matrix, and it earns a port-Hamiltonian reading solely where its dissipation matrix $\mathbf{R}$ is positive semidefinite.

Black-box forecasts carry only approximate attributions, and readings of observable labour-market cycles rest on untested dissipation conditions. The attribution in Equation~\ref{eq:shap} and the split in Equation~\ref{eq:ph} are the lens quantities that the proposal reads beside the forecaster.

\subsection{Calibrated prediction intervals}

Let $\alpha\in(0,1)$ denote the miscoverage rate, $n$ the number of absolute forecast errors in a calibration set and $\xi_{(1)}\leq\dots\leq\xi_{(n)}$, with $\xi_{(r)}\in\mathbb{R}_{\geq 0}$ for $r\in\{1,\dots,n\}$, those errors sorted in increasing order.

Split conformal inference \cite{gibbs2021adaptive} divides the observed data between a training part, used to fit the model, and a withheld calibration part, whose errors set the width of the interval. A value is accepted as a reasonable forecast when its score does not exceed the empirical quantile of the calibration scores, and with absolute errors as scores the interval is:
\begin{equation}
\Big[\hat{y}-q,\ \hat{y}+q\Big],\qquad q=\xi_{(\lceil (n+1)(1-\alpha)\rceil)},
\label{eq:cp}
\end{equation}
where $\hat{y}\in\mathbb{R}$ is the point forecast, $q\in\mathbb{R}_{\geq 0}$ is the half-width of the interval and $\lceil\cdot\rceil$ is the ceiling function.

The validity of this construction rests on exchangeable data \cite{zaffran2022adaptive}, an assumption that time series forecasting does not meet. The proposal starts from the premise that seed or dropout spreads leave forecast uncertainty uncalibrated, which this section does not establish. The interval in Equation~\ref{eq:cp} draws its width from past errors in a single pool and takes no account of the horizon or of the group of an economy. Conformal intervals can instead target conditional coverage within parts of the data, with a separate interval for each part, such as each hour of the day~\cite{xu2023conformal}.
\subsection{Data-driven starting levels for seasonal profile stability}

The pooled seasonal autoregressive--neural hybrid (PSANH) forecaster is the equal-weight average of two forecasts, one of the pooled network $f_{\boldsymbol{\theta},h}$ of Equation~\ref{eq:goal} and one of a seasonal autoregressive model fitted to each economy. The network is assembled from the pieces of the previous subsections. It starts the seasonal levels from the training data, it replaces the highway by a linear skip that reads the whole window and starts from a ridge fit, and it is trained on errors scaled by economy and by pandemic period. This subsection sets those levels, which addresses the concern named above about a start from zero, and the next one defines the network, its training and the average.

Let $\mathcal{I}_{\mathrm{tr}}\subseteq\mathcal{I}$ denote the training cells, those with an observed target dated before the period being forecast, and $n_{\mathrm{tr}}=|\mathcal{I}_{\mathrm{tr}}|$ their number. The learnable seasonal pattern of group $g\in\mathcal{G}$ is $\mathbf{S}^{\mathrm{G}}_{g}\in\mathbb{R}^{4}$ and the learnable deviation of economy $c$ is $\mathbf{S}^{\mathrm{D}}_{c}\in\mathbb{R}^{4}$, taken from the pattern of its group, both indexed by the quarter of the year. The seasonal levels of economy $c$ are the pattern of its group plus its own deviation:
\begin{equation}
\mathbf{S}_{c}=\mathbf{S}^{\mathrm{G}}_{g(c)}+\mathbf{S}^{\mathrm{D}}_{c},
\label{eq:split}
\end{equation}
where $\mathbf{S}_{c}\in\mathbb{R}^{4}$ is the vector of levels in Equation~\ref{eq:season}, so that the economies of a group share one pattern and depart from it only through their deviations.

Let $\mathcal{T}$ be the set of pairs $(c,o)$ with $(c,o,1)\in\mathcal{I}_{\mathrm{tr}}$, let $\boldsymbol{\varpi}_{c,o}\in\mathbb{R}^{1+TF+4+C}$ stack a constant, the flattened window $\operatorname{vec}(\tilde{\mathbf{X}}_{c,o})$, the indicator of the quarter of the year of $o$ and the indicator $\mathbf{1}_{c}$, and let $\mathbf{m}^{\mathrm{r}}_{h}\in\mathbb{R}^{1+TF+4+C}$ be the ridge solution of the target at horizon $h$ on $\boldsymbol{\varpi}_{c,o}$ over the training cells of that horizon, with penalty $\beta_{\mathrm{r}}\geq 0$. The solutions start the linear skip below, and the one-quarter solution also starts the seasonal levels, through its residual $\zeta_{c,o}=y_{c,o,1}-\mathbf{m}^{\mathrm{r}\top}_{1}\boldsymbol{\varpi}_{c,o}\in\mathbb{R}$. The indicator of the quarter of the year of $o$ is one of the regressors of this ridge, so the ridge absorbs the quarter-of-year pattern that the panel shares before the residual means are taken, and the start carries what the ridge leaves, the departures of each economy and group from that pattern. For a quarter of the year $\tau\in\{1,2,3,4\}$, let $\mathcal{T}_{c,\tau}=\{(c,o)\in\mathcal{T}:\operatorname{qtr}(o+1)=\tau\}$ collect the training samples of economy $c$ whose target falls in quarter $\tau$, and let $\bar{\zeta}_{c,\tau}\in\mathbb{R}$ be the mean of $\zeta_{c,o}$ over $\mathcal{T}_{c,\tau}$, set to zero when $\mathcal{T}_{c,\tau}$ holds fewer than two samples. The centered means $\tilde{\zeta}_{c,\tau}=\bar{\zeta}_{c,\tau}-\tfrac{1}{4}\sum_{\tau'=1}^{4}\bar{\zeta}_{c,\tau'}$ have no drift, and with $\mathcal{M}_{g}=\{c:g(c)=g\}$ the members of group $g$ and $\boldsymbol{\ell}_{c}=(\ell_{c,1},\dots,\ell_{c,4})^{\top}\in\mathbb{R}^{4}$, the level and the starting parameters are:
\begin{equation}
\ell_{c,\tau}=\sum_{\tau'=1}^{\tau}\tilde{\zeta}_{c,\tau'}-\frac{1}{4}\sum_{t=1}^{4}\sum_{\tau'=1}^{t}\tilde{\zeta}_{c,\tau'},\qquad \mathbf{S}^{\mathrm{G},(0)}_{g}=\frac{1}{|\mathcal{M}_{g}|}\sum_{c\in\mathcal{M}_{g}}\boldsymbol{\ell}_{c},\qquad \mathbf{S}^{\mathrm{D},(0)}_{c}=\boldsymbol{\ell}_{c}-\mathbf{S}^{\mathrm{G},(0)}_{g(c)},
\label{eq:start}
\end{equation}
where the superscript $(0)$ marks the value at which training begins. Removing the drift makes one year of seasonal changes return to its start, and only training labels enter the start.

\subsection{Pooled hybrid forecaster for accuracy by horizon}

Let $\mathbf{v}'_{h}\in\mathbb{R}^{(p+1)d_{\mathrm{rc}}+d_{\mathrm{eg}}}$ denote the head $\mathbf{v}_{h}$ of Equation~\ref{eq:lst}, widened so that it reads the group embedding beside the neural core. The core uses the same dropout rate for the recurrent and seasonal skip paths during training. Let $\mathbf{w}^{\mathrm{sk}}_{h}\in\mathbb{R}^{1+TF+4+C}$ hold the weights of the linear skip, which takes the place of the highway and starts at $\mathbf{m}^{\mathrm{r}}_{h}$. The network adds to the skip a dense read-out of the core and the group embedding, a bias and the seasonal shift:
\begin{equation}
\hat{y}^{\mathrm{net}}_{c,o,h}=\mathbf{w}^{\mathrm{sk}\top}_{h}\boldsymbol{\varpi}_{c,o}+\mathbf{v}'^{\top}_{h}\big[\operatorname{Core}(\tilde{\mathbf{X}}_{c,o});\,\boldsymbol{\varepsilon}_{g(c)}\big]+b_{h}+s_{c,o,h},
\label{eq:hybrid}
\end{equation}
where $\hat{y}^{\mathrm{net}}_{c,o,h}\in\mathbb{R}$ is the forecast of the network, $\operatorname{Core}$ is the neural part of Equation~\ref{eq:core}, $\boldsymbol{\varepsilon}_{g(c)}$ is the group embedding of Equation~\ref{eq:embed}, and $s_{c,o,h}$ is the seasonal shift computed from the levels $\mathbf{S}_{c}$ of the split above. The identity of the economy enters through those levels and through its indicator in $\boldsymbol{\varpi}_{c,o}$. Since $\operatorname{qtr}(o+4)=\operatorname{qtr}(o)$, the seasonal shift vanishes at $h=4$, so that at this horizon the network rests on the skip, the core and the group embedding. The right-hand side is the network $f_{\boldsymbol{\theta},h}(\tilde{\mathbf{X}}_{c,o},c)$, and $\boldsymbol{\theta}$ collects the convolution and recurrent weights, the horizon-wise $\mathbf{w}^{\mathrm{sk}}_{h}$, $\mathbf{v}'_{h}$ and $b_{h}$, the embedding matrix, and the seasonal parameters $\mathbf{S}^{\mathrm{G}}_{g}$ and $\mathbf{S}^{\mathrm{D}}_{c}$.

\begin{samepage}
Let $\hat{y}^{\mathrm{sn}}_{c,o,h}=u_{c,o+h-4}-u_{c,o}$ denote the seasonal-naive forecast of the change, defined when $u_{c,o+h-4}$ is observed, and $\operatorname{err}^{\mathrm{sn}}_{c,o,h}=y_{c,o,h}-\hat{y}^{\mathrm{sn}}_{c,o,h}\in\mathbb{R}$ its error, in percentage points. The error scale of economy $c$ is $\sigma_{c}=\max\big\{\sigma_{\min},\sqrt{\operatorname{mean}\big[(\operatorname{err}^{\mathrm{sn}}_{c,o,h})^{2}\big]}\big\}\in\mathbb{R}_{>0}$, with $\sigma_{\min}>0$ a floor and the mean taken over the training cells of economy $c$ whose seasonal-naive error is defined. Its normalized inverse square $\tilde{\sigma}_{c}^{-2}=\sigma_{c}^{-2}\big/\big(\tfrac{1}{|\mathcal{S}|}\sum_{(c',o')\in\mathcal{S}}\sigma_{c'}^{-2}\big)$ is dimensionless, where $\mathcal{S}$ collects the training samples, the pairs $(c',o')$ with a training cell at some horizon. Let $\mathcal{P}$ be the set of flagged quarters, 2020 Q2 to 2021 Q1, $\rho_{c,o,h}\in\mathbb{R}_{>0}$ the pandemic weight of a cell, $\beta_{\mathrm{D}},\beta_{\mathrm{G}}\geq 0$ the weights of two penalties, $\mathbf{S}^{\mathrm{D}}\in\mathbb{R}^{C\times 4}$ and $\mathbf{S}^{\mathrm{G}}\in\mathbb{R}^{|\mathcal{G}|\times 4}$ the matrices that stack the deviations and the patterns, and $\operatorname{msq}(\mathbf{M})$ the mean of the squared entries of a matrix $\mathbf{M}$. The training objective is:
\begin{equation}
\mathcal{L}(\boldsymbol{\theta})=\frac{1}{n_{\mathrm{tr}}}\sum_{(c,o,h)\in\mathcal{I}_{\mathrm{tr}}}\tilde{\sigma}_{c}^{-2}\,\rho_{c,o,h}\big(y_{c,o,h}-\hat{y}^{\mathrm{net}}_{c,o,h}\big)^{2}+\beta_{\mathrm{D}}\,\operatorname{msq}(\mathbf{S}^{\mathrm{D}})+\beta_{\mathrm{G}}\,\operatorname{msq}(\mathbf{S}^{\mathrm{G}}),
\label{eq:loss}
\end{equation}
\end{samepage}
where $\hat{y}^{\mathrm{net}}_{c,o,h}$ is the forecast of Equation~\ref{eq:hybrid}. The first term is a mean of squared errors in percentage points scaled by dimensionless weights, whereas each penalty is a mean of squared parameters, and the two weights are fixed constants that set the penalties against that term. The objective of Equation~\ref{eq:goal} weighs every observed cell equally; here two factors scale each cell. The inverse squared seasonal-naive error scale of the cell's economy measures its error against what that economy's own seasonal pattern leaves unexplained, and the pandemic weight keeps flagged targets in training without the full weight of their larger errors.

Let $\mathcal{I}^{\mathcal{P}}_{\mathrm{tr}}=\{(c,o,h)\in\mathcal{I}_{\mathrm{tr}}:o+h\in\mathcal{P}\}$ be the flagged training cells. The pandemic weight is:
\begin{equation}
\rho_{c,o,h}=\begin{cases}\kappa^{-2}, & o+h\in\mathcal{P},\\ 1, & \text{otherwise,}\end{cases}\qquad \kappa^{2}=\frac{\operatorname{mean}_{\mathcal{I}^{\mathcal{P}}_{\mathrm{tr}}}\big(\operatorname{err}^{\mathrm{sn}}_{c,o,h}/\sigma_{c}\big)^{2}}{\operatorname{mean}_{\mathcal{I}_{\mathrm{tr}}\setminus\mathcal{I}^{\mathcal{P}}_{\mathrm{tr}}}\big(\operatorname{err}^{\mathrm{sn}}_{c,o,h}/\sigma_{c}\big)^{2}},
\label{eq:pandemic}
\end{equation}
where $\kappa^{2}>0$ is one scalar for all economies, the ratio of the mean squared scaled seasonal-naive error of the flagged training cells to that of the remaining training cells, both means running over the cells whose seasonal-naive error is defined. The weight lies below one when the flagged errors exceed the others, equals one when they match, and lies above one when they fall short. The rule sees only the flagged quarters, so a disturbance outside them keeps full weight, and one scalar cannot register an economy hit harder than the rest.

The resulting training problem replaces the objective of Equation~\ref{eq:goal}:
\begin{equation}
\min_{\boldsymbol{\theta}}\ \mathcal{L}(\boldsymbol{\theta}),
\label{eq:objective}
\end{equation}
where the minimization starts at $\mathbf{S}^{\mathrm{G}}_{g}=\mathbf{S}^{\mathrm{G},(0)}_{g}$, $\mathbf{S}^{\mathrm{D}}_{c}=\mathbf{S}^{\mathrm{D},(0)}_{c}$ and $\mathbf{w}^{\mathrm{sk}}_{h}=\mathbf{m}^{\mathrm{r}}_{h}$, $\hat{\boldsymbol{\theta}}$ denotes the parameters returned by the optimizer from that start, and the fitted network is $f_{\hat{\boldsymbol{\theta}},h}$. The average below, the lenses and the intervals add nothing to this objective.

The second forecast comes from a seasonal autoregressive model fitted to one economy at a time, SARIMA for short, a member of the family of ARIMA models applicable to seasonal data~\cite{hyndman2008forecast}. With $\mathbf{p}_{c,k}\in\mathbb{R}^{2}$ the participation and employment rates of economy $c$ in quarter $k$, the model is:
\begin{equation}
u_{c,k}=\mu_{c}+\boldsymbol{\gamma}_{c}^{\top}\mathbf{p}_{c,k-4}+\varsigma_{c,k},\qquad (1-\phi_{c}\mathsf{B})(1-\Phi_{c}\mathsf{B}^{4})\,\varsigma_{c,k}=\epsilon_{c,k},
\label{eq:sarima}
\end{equation}
where $\mu_{c}\in\mathbb{R}$ is a level, $\boldsymbol{\gamma}_{c}\in\mathbb{R}^{2}$ holds the regression coefficients, $\phi_{c},\Phi_{c}\in\mathbb{R}$ are the quarterly and the seasonal autoregressive coefficients, $\mathsf{B}$ is the lag operator, $\varsigma_{c,k}\in\mathbb{R}$ the regression error and $\epsilon_{c,k}\in\mathbb{R}$ the innovation. The fit minimizes the sum of squared innovations plus a ridge penalty, with a weight $\beta_{\gamma}\in\mathbb{R}_{>0}$ on the squares of $\boldsymbol{\gamma}_{c}$, for regressors standardized over the quarters of the fit, and a weight $\beta_{\phi}\in\mathbb{R}_{>0}$, proportional to the variance of the rate over those quarters, on those of $\phi_{c}$ and $\Phi_{c}$, so that every term is in squared percentage points. Beyond one quarter the model reads its own earlier forecasts, while its regressors, dated four quarters before the target, stay observed at the origin. Its forecast of the change is $\hat{y}^{\mathrm{sar}}_{c,o,h}\in\mathbb{R}$, and it abstains when the series of the economy since its last survey break is too short. PSANH averages the two:
\begin{equation}
\hat{y}_{c,o,h}=\begin{cases}\tfrac{1}{2}\big(\hat{y}^{\mathrm{net}}_{c,o,h}+\hat{y}^{\mathrm{sar}}_{c,o,h}\big), & \text{if }\hat{y}^{\mathrm{sar}}_{c,o,h}\text{ exists},\\ \hat{y}^{\mathrm{net}}_{c,o,h}, & \text{otherwise,}\end{cases}
\label{eq:average}
\end{equation}
where the weight one half is fixed and not estimated, and $\hat{y}_{c,o,h}\in\mathbb{R}$ is the forecast of PSANH. The network is pooled over the economies, and the model of Equation~\ref{eq:sarima} is fitted to one of them.

\subsection{Post-hoc economic lenses for phase planes of observable cycles and Shapley attribution}

The set $N$ of input groups defined above holds nine groups: country identity, the regime flags, the labour-market flows, the unemployment rates by education, the shares of education composition, the long-term share, participation with employment, the youth and prime-age rates, and the history of the unemployment rate itself. The attribution reads both halves of PSANH and needs no surrogate model, whereas the cycle lens is fitted on observable series outside it. The same values place each forecast path, the four forecasts issued from one origin, by its level, the mean of the four, and its shape, the fourth minus the first, in a local biplot, whose settings are given in Section~\ref{sec:experimental-setup}. A coalition $\mathcal{B}\subseteq N$ keeps its groups. In the network the others are marked as missing through its own masks; in the model of Equation~\ref{eq:sarima}, whose fitted equation is held fixed, the series of an absent group sits at its mean over the quarters of the fit. The coalition value is therefore a forecast of PSANH itself:
\begin{equation}
\nu_{c,o,h}(\mathcal{B})=\tfrac{1}{2}\Big(f_{\hat{\boldsymbol{\theta}},h}\big(\tilde{\mathbf{X}}^{\mathcal{B}}_{c,o},\,c^{\mathcal{B}}\big)+\hat{y}^{\mathrm{sar}}_{c,o,h}(\mathcal{B})\Big),
\label{eq:coalition}
\end{equation}
where $\tilde{\mathbf{X}}^{\mathcal{B}}_{c,o}\in\mathbb{R}^{T\times F}$ is the window with the entries of the groups outside $\mathcal{B}$ set to zero and flagged as missing, $c^{\mathcal{B}}$ is the economy $c$ when country identity belongs to $\mathcal{B}$ and otherwise the identifier for an unknown economy, an additional value that the network accepts for its economy argument, and $\hat{y}^{\mathrm{sar}}_{c,o,h}(\mathcal{B})$ is the forecast of the seasonal model for the coalition; without that model the value is the first term alone, undivided. Only two groups reach the seasonal model, the own unemployment history and participation with employment. Shapley values are linear in the coalition value, so those of the average are the average of those of its halves and stay exact. Without country identity the economy is unknown to the network, so what it learned about that economy, its seasonal deviations and its indicator in the skip, drops out; the attribution of this group therefore holds the level and the season of the economy. The attribution of group $j$ is its Shapley value of Equation~\ref{eq:shap} for the coalition value $\nu_{c,o,h}$, computed exactly over every coalition of the nine groups instead of by sampling, and the signed attributions add up to the full forecast net of the forecast with every group missing. This attribution is a post-hoc account of the forecasts and cannot see a causal effect of an input.

The cycle lens reads the observable series of Equation~\ref{eq:phase} as four-quarter moving averages standardized within each economy on the quarters through 2022, and fits $\mathbf{A}$ by pooling the economies, with off-diagonal entries $A_{12}$ and $A_{21}$ and the identity $\mathbf{I}\in\mathbb{R}^{2\times 2}$. The four planes are those of the long-term share, of vacancies in the Beveridge plane, of the wage share in the Goodwin plane and of informality. The fit is read as a quarterly Euler step, so stability asks that every eigenvalue of $\mathbf{I}+\mathbf{A}$ lie inside the unit circle, and the split of Equation~\ref{eq:ph} earns a port-Hamiltonian reading, with energy $\tfrac{1}{2}\lVert\mathbf{z}\rVert_{2}^{2}$, only when the dissipation matrix is positive semidefinite:
\begin{equation}
\max\big\{\big|\lambda_{1}(\mathbf{I}+\mathbf{A})\big|,\big|\lambda_{2}(\mathbf{I}+\mathbf{A})\big|\big\}<1,\qquad \mathbf{x}^{\top}\mathbf{R}\,\mathbf{x}\geq 0\quad\text{for all }\mathbf{x}\in\mathbb{R}^{2},
\label{eq:phconditions}
\end{equation}
where $\lambda_{1}(\cdot),\lambda_{2}(\cdot)\in\mathbb{C}$ denote the two eigenvalues of a $2\times2$ matrix, ordered by decreasing modulus. With $\omega$ the angular frequency of the eigenvalues, the period of the cycle is $2\pi/\omega$ quarters, a positive decay $\delta$ marks a damped cycle, and the sign of $\tfrac{1}{2}(A_{21}-A_{12})$ gives the direction of rotation, positive for a counterclockwise turn in the plane of the two coordinates taken in that order and negative for a clockwise one. The energy is fixed as the squared norm, so the dissipation reflects the data and not a chosen energy. A pair that meets both conditions earns the reading for its fitted linear step only, and the conditions cannot see a nonlinear coupling or a causal mechanism, so the cycle readings stay descriptive.

\subsection{Group-conditional conformal prediction for interval calibration}

Let $\mathcal{E}_{h,g}$ be the absolute errors of earlier forecasts at horizon $h$ in group $g$ whose target was observed by the origin of the new forecast, $n_{h,g}=|\mathcal{E}_{h,g}|$ their number and $\xi^{h,g}_{(1)}\leq\dots\leq\xi^{h,g}_{(n_{h,g})}$ the errors sorted in increasing order, and let $\xi^{h}_{(r)}$ and $n_{h}$ denote the same quantities with the groups pooled. The group-conditional interval takes its width from the quantile of its own horizon and group, and falls back to the horizon alone when the cell holds fewer than $n_{\min}=20$ errors:
\begin{equation}
\hat{y}_{c,o,h}\pm\hat{q}_{h,g(c)},\qquad \hat{q}_{h,g}=\begin{cases}\xi^{h,g}_{(\lceil (n_{h,g}+1)(1-\alpha)\rceil)}, & n_{h,g}\geq n_{\min},\\ \xi^{h}_{(\lceil (n_{h}+1)(1-\alpha)\rceil)}, & \text{otherwise,}\end{cases}
\label{eq:gcp}
\end{equation}
where $\hat{q}_{h,g}\in\mathbb{R}_{\geq 0}$ is the half-width, defined when the rank does not exceed the number of errors, that is, when $\alpha\geq 1/(n+1)$ for that number $n$. Unlike the single pool of Equation~\ref{eq:cp}, the quantile is taken inside a horizon and a group, the per-part variant of conformal inference with horizon and economy group as the parts, so the width follows the spread of the errors of that cell, and pandemic residuals stay in the calibration set. The quantile guarantees marginal coverage only for exchangeable errors, so it controls coverage on average over its cell and cannot see an economy whose errors differ from those of its group, nor a shift of the error distribution after the calibration period.

Four separate intervals do not promise that a whole path stays inside them. A band for the path scales every error by the size usual at its horizon and group. With $a_{h,g}\in\mathbb{R}_{>0}$ the mean of the errors in $\mathcal{E}_{h,g}$ and $e_{c,o,h}=y_{c,o,h}-\hat{y}_{c,o,h}\in\mathbb{R}$ the signed error of an earlier path of economy $c$ from origin $o$, the score of that path is $\max_{h}|e_{c,o,h}|/a_{h,g(c)}$, so that errors of different horizons and groups can be compared in one maximum and pooled. The band is:
\begin{equation}
\hat{y}_{c,o,h}\pm Q\,a_{h,g(c)},\qquad h=1,\dots,4,
\label{eq:band}
\end{equation}
where $Q\in\mathbb{R}_{>0}$ is the $\lceil(n_{\mathrm{p}}+1)(1-\alpha)\rceil$-th smallest score of the $n_{\mathrm{p}}\in\mathbb{N}$ earlier paths, of all groups, whose four outcomes were observed by the origin, defined when that rank does not exceed $n_{\mathrm{p}}$. The band aims at the four outcomes together. Since $Q$ pools the groups, it cannot see a group whose scaled errors differ from the rest, and the maximum does not tell at which horizon a path failed.

\begin{figure}[!htbp]
\centering
\includegraphics[width=\textwidth]{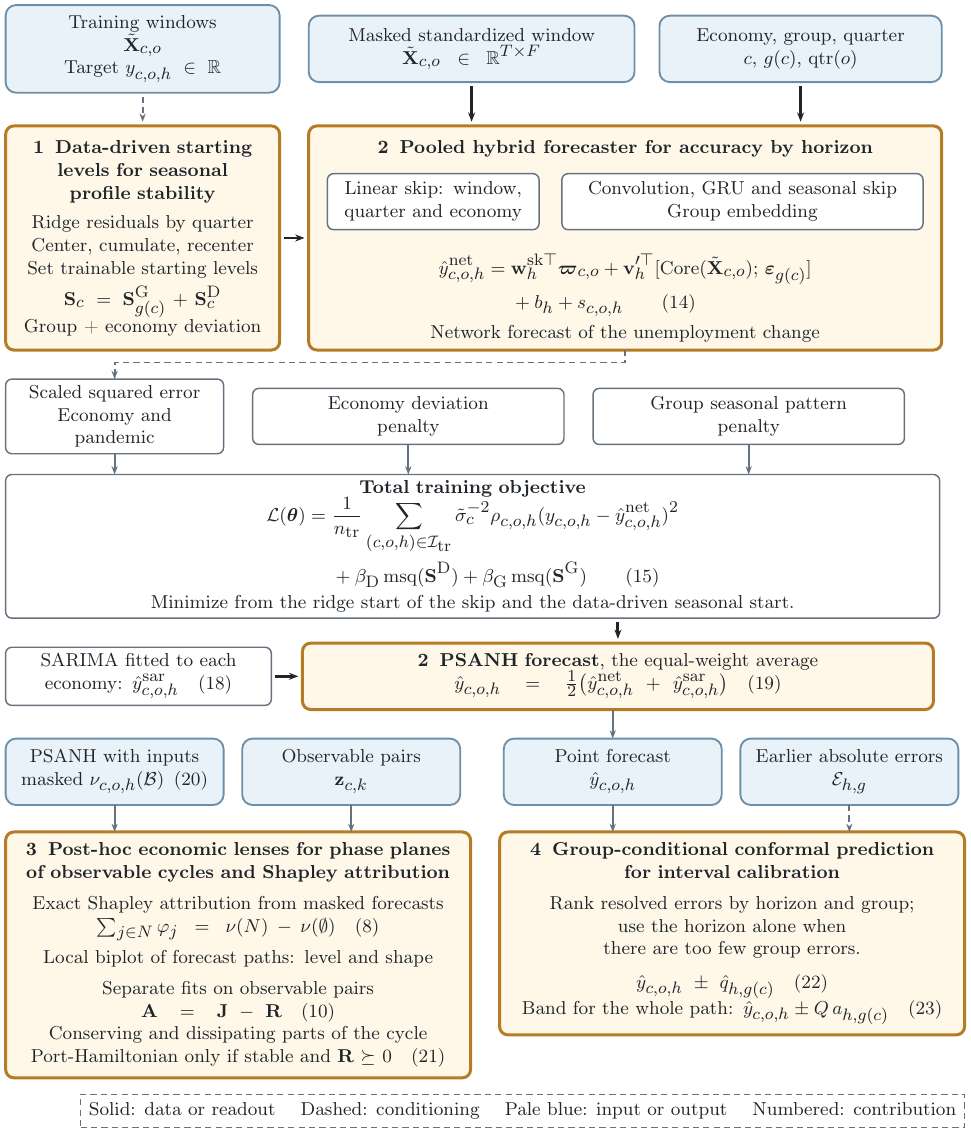}
\caption{The numbered panels follow the four contributions in the order of the four subsections above: the starting levels, the pooled forecaster, the post-hoc lenses and the conformal prediction. The solid arrows convey data and derived quantities; dashed arrows mark conditioning, that is, supervision or calibration. Pale blue nodes mark inputs and outputs.}
\label{fig:mm-proposal}
\end{figure}

Figure~\ref{fig:mm-proposal} summarizes PSANH, from the input window and the country index to the forecast and the readings built on it.

\section{Experimental Set-Up}\label{sec:experimental-setup}
This section describes the evaluation of PSANH in enough detail to repeat it without the results. It specifies the dataset and the forecast target, then the assessment and method comparison, and finally the training details.
The dataset combines two public sources of quarterly labour-market statistics: ILOSTAT (requested through \url{https://rplumber.ilo.org/data/indicator/}) supplies the target series and the inputs, and Eurostat (dataset lfsi\_long\_q) supplies optional inputs. ILOSTAT provides quarterly labour-force-survey series that are not seasonally adjusted and cover both sexes, and the target is its unemployment rate for persons aged 15 and above, hereafter the full range. That rate follows the harmonized international definition, under which a person is unemployed when without work, available to start one and actively looking for it, and the working-age population starts at age 15. Seasonal adjustment was not applied or borrowed. An adjusted rate for every one of the 28 economies is not offered by ILOSTAT, by Eurostat or by the OECD, and where adjusted series exist their methods differ from country to country; the raw rate comes from a single source under a single definition. Because analysts usually follow the adjusted figure, a reader of these forecasts needs either to set each against the value observed four quarters earlier or to remove the seasonal component afterwards. Eurostat contributes the quarter-on-quarter transition rates of the lfsi\_long\_q dataset; they describe flows between employment, unemployment and inactivity and enter as optional inputs. These flows are available, to different extents, for 22 European and Balkan economies and are missing for the six Latin American economies. Both sources were downloaded on 18 December 2026. The same download holds two further Eurostat datasets that are not model inputs: jvs\_q\_nace2, the job vacancy rate of the business economy for all sizes, and the quarterly national accounts, the compensation of employees and output at current prices, both not seasonally adjusted. The vacancy rate gives the Beveridge plane, the relation between unemployment and vacancies, which is tightly negative in United States data~\cite{chen2025deeprl}.

Together these sources define a panel of 28 economies in four groups, sampled quarterly. The 19 European economies are Austria, Belgium, Switzerland, Cyprus, Czechia, Germany, Finland, Greece, Hungary, Italy, Lithuania, the Netherlands, Norway, Poland, Portugal, Romania, Slovenia, Sweden and Turkiye, and the 3 Balkan economies are Serbia, Montenegro and North Macedonia. The 4 Pacific Alliance economies are Colombia, Chile, Mexico and Peru, and the 2 remaining Latin American economies are Uruguay and the Dominican Republic. Membership of the European and Balkan part follows data coverage: it keeps the 20 economies that have no gap in the Eurostat transition tables between 2023 and 2025, and it takes in Montenegro and North Macedonia as a design choice even though they fail that test. Those tables matter because unemployment can be forecast from inflow and outflow rates~\cite{barnichon2016forecasting}. Data availability in the evaluation years therefore entered the selection, whereas the unemployment figures and the forecast errors did not, a filter that may tilt the sample towards statistical offices that publish regularly. The grouping is geographic; it drives the group embedding, the seasonal levels that members share and the interval calibration. Arranging the economies instead by their labour institutions, their degree of informality or their job protection would mean fitting the models again, with a measure that exists on equal terms for the whole panel. Series start in 2000 or 2001 for most economies, in 2004 for North Macedonia, in 2006 for Turkiye, in 2008 for Serbia and in 2010 for Chile and Montenegro. The panel mixes economies of four groups that start in different quarters, and four of them change survey source inside their series.

Every economy and quarter of that panel is described by a set of series that are cut into input windows. The input holds 18 series of three kinds, and the first kind comprises five ILOSTAT rates: the unemployment rate for the full range, the unemployment rate for ages 15 to 24, the unemployment rate for ages 25 and above, and the participation rate and the employment rate for the full range. Seven structure series form the second kind: the share of the unemployed out of work for twelve months or more, the labour-force shares of three education aggregates (advanced, intermediate and basic), and the unemployment rates of those same three aggregates. Six Eurostat flow rates form the third kind: employment to unemployment, employment to inactivity, unemployment to employment, unemployment to inactivity, inactivity to employment and inactivity to unemployment. Two regime flags, a survey-break flag and a pandemic flag, and one availability mask for each of the 18 series accompany them. Each window follows the sliding-window form of multivariate forecasters such as LSTNet~\cite{lai2017lstnet}. The input is therefore a tensor with several variables per economy and quarter: for an economy $c$ and an origin quarter $o$, the last observed quarter, a window of eight lags from $o-7$ to $o$ is taken, and stacking the 28 economies gives a tensor of economies by lags by variables. The economy, a group embedding over the four groups and the quarter of the year of the origin enter alongside this tensor; the economy and that quarter select the seasonal term of PSANH and enter its linear skip. The unemployment rate for the full range is the target series and also an input, but every series enters the window only up to the origin, so no quarter being forecast is visible to any input.

Each window is paired with a target, the change in the unemployment rate between the origin and a later quarter. For horizon $h$ the target is the rate at quarter $o+h$ minus the rate at the origin $o$, measured in percentage points for the full range, with $h = 1, 2, 3, 4$ quarters and four outputs per window. Montenegro's four 2023 quarters repeat one unemployment rate in the source and were left unchanged.

\subsection{Data Partition and Time-Series Cross-Validation}\label{sec:partition}

A random split would let a forecaster learn from quarters later than those it predicts, so the windows were divided in chronological order, as LSTNet does with its training, validation and test sets. One such division yields a single test period; time-series cross-validation repeats it from a forecast origin that moves forward~\cite{petropoulos2022forecasting}. Here the origin advances by one year at a time, and each step is a fold with the same three segments for every economy and every forecaster. In the fold of year $Y$, the test segment holds the four origins from the last quarter of $Y-1$ to the third quarter of $Y$. The validation segment holds the same four origins one year earlier, with the targets dated before $Y$, and the training segment holds the windows before them, with the targets dated before $Y-1$. A forecaster with something to choose, such as a penalty or an epoch count, is fitted on the training segment and chosen by its error on the validation segment. It is then refitted on every target dated before $Y$, including those of the earlier windows that had been left out for falling in $Y-1$, and forecasts the test segment. A forecaster with nothing to choose is fitted once, on the same targets, except the per-country seasonal model, which is refitted at every origin on the data observed by then. The training segment grows with each fold, and the tested outcomes dated in one year serve for validation in the next fold.

The folds of 2023, 2024 and 2025 are held out, with targets from 2023 Q1 to 2025 Q4, and forecast accuracy is reported on them. They have 8,105, 8,523 and 8,971 training cells, 268, 280 and 280 validation cells, and 448, 448 and 280 test cells, where a cell is one economy, origin and horizon. The 1,176 test cells split into 336, 308, 280 and 252 at one to four quarters, because the targets stop at 2025 Q4 and each horizon starts one quarter later than the previous one. The folds of 2012 to 2022, built by the same rule, served to develop PSANH and to start the calibration of its intervals; their targets end in 2022 Q4 and comprise, with the earlier quarters, 2,245 windows and 8,523 cells.

Each segment was placed for a reason. The test years are the three most recent calendar years that ILOSTAT covers in full for the 28 economies, so every quarter of the year enters the one-quarter error equally often. These years hold no broad recession, and for that reason the crises since 2008 are read apart, by episode. The validation year is the one that precedes the test year: it spans the four seasons, and it is the closest to the conditions being forecast that can be used without touching the test. Training takes all the earlier quarters, the pandemic included, which discards no quarter of series that in Chile and Montenegro start only in 2010.

\begin{figure}[t]
\centering
\includegraphics[width=\textwidth]{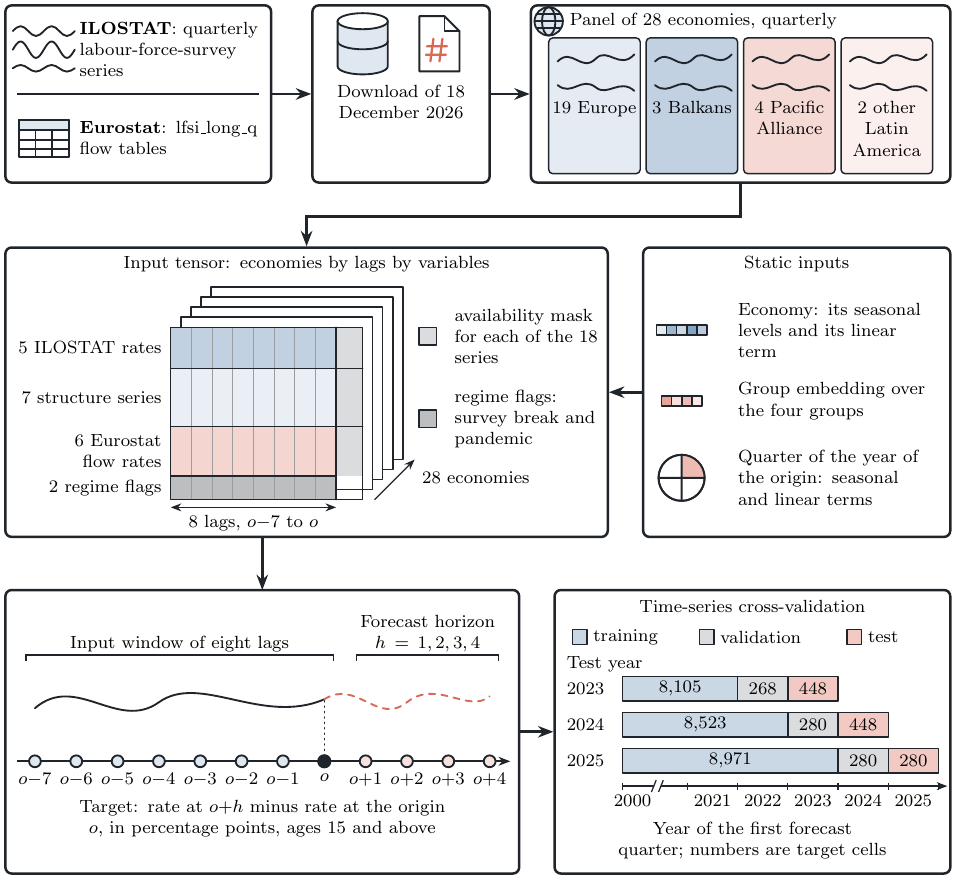}
\caption{The diagram shows how the sources become the economy panel and the input tensor with its masks and static inputs. The dashed line marks the horizons of one to four quarters forecast from the origin. The last panel shows the held-out folds: each trains on the past, validates on the next year and is tested on the year after, once refitted on every target dated before the test year.}
\label{fig:dataset-construction}
\end{figure}

Leakage is prevented because no model is fitted on a target dated after the first origin that it serves. Had each test year been defined by the dates of its targets instead of its origins, a forecast four quarters ahead could come from a model fitted on quarters that had not yet happened at its origin. Under the rule used here, the scaling of the inputs, the weights, the choices made on the validation segment and the errors that set the intervals all come from dates up to the origin. The test error thus approximates what an agency would obtain by refitting its network once a year and its seasonal model every quarter, and forecasting the next four quarters from the latest observed one. Two differences from that situation remain, the use of revised figures and a design settled with the test results known, and Section~\ref{sec:limitations} discusses both. Figure~\ref{fig:dataset-construction} illustrates how the sources were combined into the panel, how the input tensor was cut from it, and how the targets were divided into folds.

\subsection{Assessment and Method Comparison}

The assessment used the chronological panel described above because the comparison required forecasts of the same quarterly target across economies, alongside seasonal profiles, phase planes, input attributions and interval coverage. All forecasts come from the held-out folds of Section~\ref{sec:partition}, whose forecast origin moves forward in time. Forecasts from seeds 801, 802 and 803 were averaged before scoring, so each economy, origin and horizon contributed one prediction per forecaster. Each paired contrast used only cells available to both methods, so their forecasts were compared on the same outcomes.

PSANH was compared with seven other forecasters, which cover simple references, an econometric model, linear regression, classical machine learning and a neural network. Two of them need no fitting, and both are simple references in the forecasting studies of Section~\ref{sec:related-work}. Persistence carried the last observed unemployment rate forward to every horizon, the random-walk benchmark. Seasonal naive repeated the rate of the same quarter of the previous year, a simple univariate reference for seasonal data.

Two others were fitted to one economy at a time. The local linear model regressed the change at each horizon on a constant, the last four standardized unemployment rates and quarter dummies, by minimizing $\sum_{i=1}^{m}(y_{i}-\mathbf{r}_{i}^{\top}\mathbf{a})^{2}+0.01\,m\,\lVert\mathbf{a}_{-0}\rVert^{2}$ over the training windows of the economy, where $\mathbf{r}_{i}\in\mathbb{R}^{q}$ holds those regressors for window $i$ of the $m$ available and $\mathbf{a}_{-0}$ is the coefficient vector $\mathbf{a}\in\mathbb{R}^{q}$ without its constant. Univariate autoregressive models of this kind serve as baselines in time-series forecasting comparisons, that of LSTNet among them. The seasonal autoregressive integrated moving-average regression (SARIMA), a member of the seasonal ARIMA family~\cite{hyndman2008forecast}, is the model of Equation~\ref{eq:sarima} on its own, iterated to four quarters. Its two autoregressive coefficients were chosen from a grid of nine stationary values in $[-0.9,0.9]$ each, and presample errors were reset to zero at each survey break.

The remaining three were pooled over the economies. The ridge regression forecast each horizon as $\mathbf{x}_{i}^{\top}\mathbf{b}$, with the penalty $\lambda\sum_{j=1}^{p}w_{j}b_{j}^{2}$ on its squared error. The vector $\mathbf{x}_{i}\in\mathbb{R}^{p}$ holds a constant, the flattened standardized window, quarter dummies, country indicators and country-by-target-quarter dummies, $\mathbf{b}\in\mathbb{R}^{p}$ their coefficients, and the weight $w_{j}\in\{0,1,10\}$ is zero for the constant, ten for the country terms and one otherwise. The penalty $\lambda\in\mathbb{R}_{>0}$ was chosen from the grid $0.001$, $0.01$, $0.1$, $1$ and $10$ by mean absolute error on the preceding year. Ridge-regularized vector autoregression is a popular linear baseline for multivariate time-series forecasting, against which LSTNet itself was evaluated. Gradient boosting, one of the decision-tree methods that the forecasting review of Section~\ref{sec:related-work} lists for machine-learning forecasting, read the inputs of the ridge and the season of the target with one model per horizon, and added $0.05\sum_{m=1}^{200}t_{m}(\mathbf{x}_{i})$ to a constant, where each $t_{m}$ is a regression tree and the errors are weighted by economy. Pooled LSTNet, which joins convolutional and recurrent layers to an autoregressive part, was trained on the windows and folds of PSANH but has neither its group embedding nor its seasonal term.

Five controls separate what each part brings to PSANH. Three average LSTNet, the ridge and gradient boosting with the same SARIMA forecasts by the rule of Equation~\ref{eq:average}. The other two leave the average out: the network of PSANH on its own, and that network with LSTNet's autoregressive highway on the last four unemployment rates in place of the linear skip.

Accuracy by horizon was measured in percentage points by the mean absolute error (MAE):
\begin{equation}
\mathrm{MAE}_{h}=\frac{1}{|I_h|}\sum_{i\in I_h}|y_i-\hat y_i|,
\label{eq:es-accuracy}
\end{equation}
where $I_h$ is the set of cells a forecaster scored at horizon $h$, $i$ indexes its cells, and $y_i$ and $\hat y_i$ are the observed and forecast changes. Comparisons between two forecasters used the paired mean absolute-error difference:
\begin{equation}
\Delta_{b,h}=\frac{1}{|I_{b,h}|}\sum_{i\in I_{b,h}}
\bigl(|y_i-\hat y_i|-|y_i-\hat y_i^{(b)}|\bigr),
\label{eq:es-contrast}
\end{equation}
where $I_{b,h}$ is the set of cells common to both methods at horizon $h$, and $\hat y_i^{(b)}$ is the prediction of baseline $b$. Two-sided 95\% intervals came from 2,000 paired bootstrap draws with generator seed zero, once resampling target quarters and, separately, once resampling economies, so that each draw kept together the errors of both methods on every cell that shares the resampled unit. The pairs bootstrap likewise resamples whole observations rather than residuals~\cite{goulet2024randomforest}. Results are presented in two views, the next quarter and the whole path: the error of a path is the mean absolute error over the four quarters forecast from one origin by one fitted model. In each view the eight forecasters were ranked within every economy, and the Friedman rank-sum test asked whether their ranks differ, followed by paired Wilcoxon signed-rank tests, the tests used to compare forecasting networks over many series~\cite{hewamalage2021recurrent}. These tests took the mean paired difference of each economy as one observation, and compared PSANH with each other forecaster at a significance level of $0.05$. The Wilcoxon test is non-parametric, so it does not assume normal differences. The paired $t$-test, which does, is reported as a complement, since a $t$-test is also the form that the Diebold--Mariano comparison of two models can take~\cite{goulet2022macroforecasting}. The Diebold--Mariano test asks whether two forecasts are equally accurate on average. It reads the differences over time, and this design has only 12 target quarters and nine path origins, against 28 economies. The $p$-values of the Wilcoxon and $t$ tests carry Holm's correction over the seven comparisons of a view, a procedure uniformly better than Bonferroni's~\cite{aickin1996holm}. The controls stand beside them with uncorrected values, and as a sensitivity check the correction over the path is repeated with the network with the highway as an eighth comparison. A difference that is not significant is not read as equality.

Interval calibration was assessed separately from point accuracy. Distribution drift can also violate exchangeability~\cite{barber2023conformal}, so the nominal interval level alone does not establish calibration on the panel. Here the empirical, group-conditional calibration rule of Equation~\ref{eq:gcp} used the absolute errors of all forecasts since 2012 whose outcome was observed by the origin, including the pandemic quarters. Calibration fell back to the horizon alone when fewer than 20 prior errors were available for the group at that horizon. Coverage and mean interval width were computed as
\begin{equation}
\widehat C_{J}=\frac{1}{|J|}\sum_{i\in J}\mathbf{1}\{L_i\le y_i\le U_i\},
\qquad
\widehat W_{J}=\frac{1}{|J|}\sum_{i\in J}(U_i-L_i),
\label{eq:es-coverage}
\end{equation}
where $J$ collects the scored cells in an economy group, $\mathbf{1}$ is the indicator, and $L_i$ and $U_i$ are the prediction interval limits for cell $i$. The nominal level was $90\%$, and coverage between $85\%$ and $95\%$ in a group after pooling the horizons, five points on either side of the nominal level, is read as calibrated, without a significance test. Mean width was reported beside it. For the band of Equation~\ref{eq:band} the measure is the share of paths whose four outcomes all fall inside it, beside the same share for the four separate intervals.

Seasonal profile stability was assessed by comparing the data-driven and zero seasonal starts while keeping the rest of PSANH fixed. For each annual fold and start, the reported stability statistic was the smallest Pearson correlation between any seed pair after flattening each seed's economy-by-quarter matrix of seasonal levels. Comparing seeds addresses the parameter uncertainty of forecasting networks, which changes with their random start. A profile correlation of at least $0.9$ is read as stable. The error of the two starts was compared by Equation~\ref{eq:es-contrast} with the same two resampling units, at one quarter and over the whole path, in all 28 economies and in Finland, Colombia, Turkiye, Peru and Serbia, the five with the largest seasonal amplitude on the data up to 2022. A start is read as lowering the error only when both intervals exclude zero in its favour.

The phase planes of observable cycles were fitted without forecast targets from the held-out folds and independently of PSANH. The planes paired unemployment with the long-term share, vacancies and the informal employment share, and paired the employment rate with the wage share. The primary treatment used four-quarter moving averages standardized within each economy; calendar-year means and quarterly values with quarter-of-year means removed were robustness checks, so that the reading can be compared with and without that way of removing the season. One-year moving averages make the slow movement of quarterly estimates visible, the use they have in the macroeconomic random forest of Section~\ref{sec:related-work}. A pooled flow field and the economies' trajectories formed the qualitative instrument, alongside tests for a complex eigenvalue pair with a negative real part, agreement of at least two thirds of the economy rotation signs and a bootstrap decay interval excluding zero. These tests read cycles from a fitted linear system, since complex eigenvalues of a first-order bivariate linear system indicate genuine oscillations~\cite{kohler2022linearvar}. A plane with fewer than ten economies was inconclusive, and a port-Hamiltonian reading was kept distinct from the spiral criterion by checking whether the symmetric dissipation component was positive semidefinite in the bootstrap draws. That check follows the port-Hamiltonian structure, in which a positive semidefinite dissipation matrix describes the energy losses of the system~\cite{roth2025stable}. The thresholds of this section, namely the profile correlation of $0.9$, the coverage range, the two-thirds rotation agreement, the ten-economy floor and the 20-error fallback, were not tuned on the evaluation years.

Shapley attribution was read qualitatively from the shares of absolute attribution by input group, forecast horizon and economy group. Local accuracy, one of the properties of additive Shapley attributions, requires the baseline and the attributions together to recover the model output. The exact group calculation of Equation~\ref{eq:coalition} used PSANH's masks for absent inputs, and its efficiency residual, the sum of the nine group attributions minus the difference between the full-input and all-masked forecasts, measured exact additivity for each prediction. The absolute tolerance for that residual was $10^{-6}$ percentage points. The attribution is therefore reported as an exact additive decomposition of each forecast, and its shares are read descriptively. The same groups and masks attributed the forecasts of the ridge, gradient boosting and the pooled LSTNet, so that the explanations of the four pooled forecasters can be compared. Two further readings join the lenses: rank correlations between the change that three of the phase planes imply and what PSANH attributes and forecasts, and a table that places the error, the leading input group, the biplot cluster and the turn of each economy side by side.

\begin{figure}[!t]
\centering
\includegraphics[width=\textwidth]{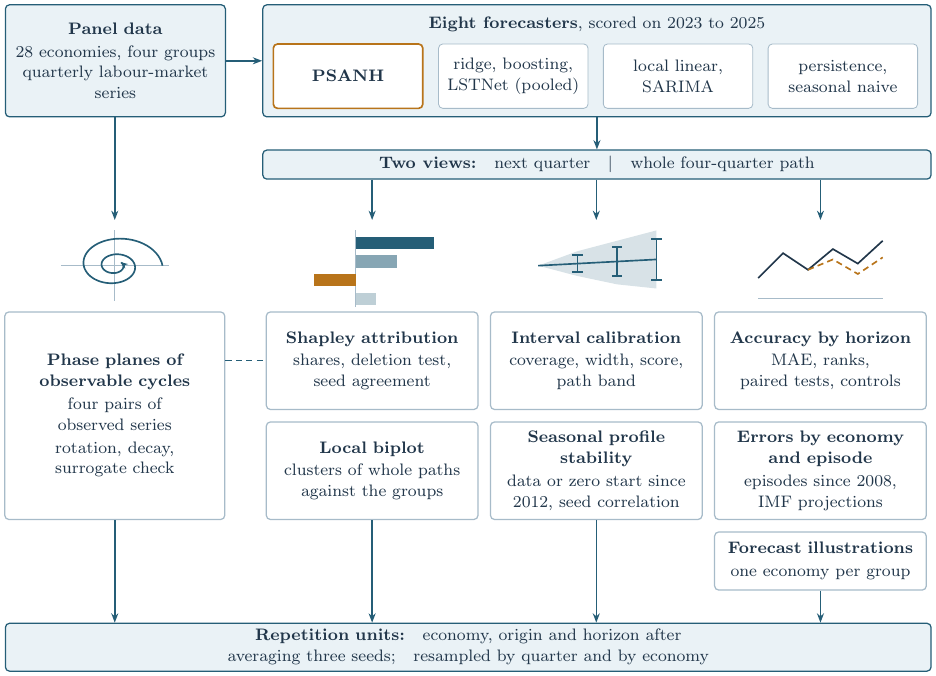}
\caption{Path of the evaluation from the panel data to the repetition units. The eight forecasters feed accuracy by horizon, some of them feed forecast illustrations and errors by economy and episode, and the four pooled ones feed Shapley attribution. Interval calibration, seasonal profile stability and local biplot read PSANH alone. Phase planes of observable cycles use the observed series, and the dashed line is a rank correlation. Sketches are schematic.}
\label{fig:es-assessment}
\end{figure}

Before the aggregate accuracy, the results show illustrative forecasts of PSANH for one economy per group, selected by median seasonal amplitude on the training profiles of the 2022 fold and therefore independently of held-out forecast error. No confusion matrix, receiver operating characteristic curve or latent-space separation plot applies, since the target is a continuous change and not a class. Figure~\ref{fig:es-assessment} follows the whole evaluation, from the panel data to the repetition units, and places each reading under the forecasts or the series that it uses.
The inputs of PSANH come from labour-force surveys alone; job vacancies are not among them, since the source used here covers them for 19 of the 28 economies. No missing value was imputed, so that no unobserved quarter could pass for a survey measurement: each gap entered the window as a zero beside the availability mask of its series, which lets a recurrent network read missingness directly~\cite{che2018recurrent}. Each series was standardized with the mean and standard deviation of the training windows of its fold, which keeps later quarters out of the scale and the inputs of the recurrent network away from the saturated range of its activations, as the study of recurrent networks in Section~\ref{sec:related-work} asks. Pandemic targets stayed in training with a reduced weight in the loss, since omitting such extreme observations discards the information of their quarters~\cite{carriero2024covid}, and the pandemic and survey-break flags remained inputs.

The windows were partitioned in time and never at random, in the annual folds of Section~\ref{sec:partition}, with one refit per fold and seed. The errors since the fold of 2012 supplied the conformal calibration residuals, a calibration set kept apart from the data that fitted PSANH.

Within each fold, the network was trained with AdamW at a learning rate of 0.005 and a weight decay of 0.01, full batch, for at most 300 epochs. The convolution had width 3 with 32 channels and a ReLU activation, the recurrent layer was a GRU with 32 units, and the skip recurrence linked states four quarters apart, giving one sequence per quarter of the year with 32 units. The linear skip read the flattened window with its masks, the quarter of the origin and the indicator of the economy, and a group embedding of dimension 4 entered beside the core. Dropout was set to 0.2, inside the range of 0.1 to 0.2 that LSTNet reports. The regularization weights were 0.1 for the country seasonal deviations and 0.01 for the group seasonal pattern, so that the group pattern moves freely while each economy stays near it; no source fixes these weights, which were set on the training years. A floor of 0.1 percentage points kept the seasonal-naive scale of the loss away from zero, so that the weight of an economy whose seasonal-naive errors are almost nil stays bounded.

These settings were chosen on folds whose targets end in 2022, and no hyperparameter search was run on the evaluation years. The linear part, highway or skip, and the average with the seasonal model were chosen among 23 configurations by the lowest path error on the origins of 2012 to 2018. The configurations varied the linear part, the loss, the regularization and the embedding, with and without the average, and included one average with the ridge. Section~\ref{sec:rd-accuracy} compares the errors of the skip and the highway, on those origins and on those of 2019 to 2022, read after the choice as a check, and Section~\ref{sec:limitations} states the limits of this choice. The only per-fold choices were the ridge penalty and the epoch count, both selected by grid search on the validation year, the practice that LSTNet follows for its tunable hyper-parameters. The ridge penalty set the start of the skip and of the seasonal levels, and it was drawn from the grid 0.001, 0.01, 0.1, 1 and 10 as the value with the smallest mean absolute error on that year. The epoch count was the earliest epoch, between 1 and 300, with the smallest masked mean absolute error on it. Network seeds 801, 802 and 803 were used, and the seed-mean forecast was scored. The seasonal model of Equation~\ref{eq:sarima} was refitted at every origin on the data observed by then. It needs at least eight uninterrupted quarters since the last survey break, two full seasonal cycles, and otherwise gives no forecast. Its ridge weights were $\beta_{\gamma}=0.1$, for standardized regressors, and $\beta_{\phi}$ equal to 0.25 times the variance of the rate, taken as at least one so that a flat series is still penalized. Both keep the fit stable on short series.

The comparators shared these folds, and the epochs of the pooled LSTNet and the penalty of the ridge were chosen by the same rule as those of PSANH. The squared error of the ridge was averaged over the training windows before its penalty was added. The pooled LSTNet had the layer sizes, dropout and optimizer settings given above for the network of PSANH, with a highway on the last four unemployment rates, and was trained with the same windows, folds, seeds and seasonal-naive scaling of the loss as PSANH, but without the pandemic weight. Gradient boosting used histogram trees with a learning rate of 0.05, 200 iterations and at least 20 samples per leaf, fitted in sequence to the squared error and weighted by the seasonal-naive scale of each economy; these values were not tuned. The control with the highway shared the core, the seasonal levels, the loss, the pandemic weight and the seeds of PSANH.

The interval ablation removed the group condition and calibrated by horizon alone, the fallback rule of Equation~\ref{eq:gcp}. Besides coverage and width, it used the interval score, the width plus $2/\alpha$ times the distance by which an outcome falls outside its interval, with $\alpha=0.1$, averaged over all outcomes; it is a proper scoring rule, and lower is better.

The faithfulness of the attribution was read with a deletion test, which removes the inputs ranked as most relevant first and measures how much the output changes~\cite{samek2017evaluating}. For each held-out forecast and seed, the $k$ input groups of largest absolute Shapley value were masked, for $k$ from one to three, and the mean absolute change of the forecast was divided by its mean over all other choices of $k$ groups. The ratio was computed in both views for the four pooled forecasters, without the average and with each one averaged with the same SARIMA forecasts, with a 95\% interval from 2,000 resamples of economies drawn with generator seed zero. The shares and the ratio of the first group were also read in each economy, and within each of those two sets the ratios of PSANH were compared with those of the other three forecasters by Wilcoxon tests on their logarithms over economies, with Holm's correction over the three comparisons of a view. The panel ratios were read again without the economy where the two groups of the seasonal model offset most. The paired tests were also repeated without Montenegro, whose 2023 rates repeat one value in the source. These readings were added once the held-out results were known. The agreement between the three seeds was read as the cosine of the attribution vectors of one forecast.

The thresholds of the assessment carry their own reasons. The coverage band of $85\%$ to $95\%$ fails intervals that under-cover and intervals so wide that they cover trivially, and it admits a departure from exact coverage because in many real applications the distribution of inputs and outcomes is not expected to be stationary. The calibration floor of 20 is the first round count above the 19 errors at which the rank of the $90\%$ quantile stops being the largest earlier error. The attribution tolerance is of the order of single-precision rounding for a rate near ten percent. The penalty of 0.01 per sample steadies the local fits on the short series of one economy, and the tenfold weight on country effects shrinks each economy toward the pooled level; both are the authors' choices. Below a correlation of $0.9$ the seasonal profiles cannot serve for country comparison, two thirds of rotation signs lie above the one half expected if the direction carried no common pattern, and fewer than ten economies are too few to fit a plane.

The seasonal start was ablated by training the network of PSANH with its seasonal levels starting from zero, with the same seeds and folds, and averaging it with the same SARIMA forecasts. The two starts were also compared on the folds of 2012 to 2022, without and with the pandemic folds of 2020 and 2021. The two starts and the agreement between seeds were also read on the network alone, without the average. Profile stability was read across seeds because varying only the random initialization of a network before training can change its learned representations substantially~\cite{mehrer2020individual}.

The four phase planes used the long-term share of unemployment in 26 economies, the Eurostat job vacancy rate in 19, the ILOSTAT informal employment share, downloaded on 14 December 2026, in six, and, for the Goodwin plane in 21 economies, the employment rate taken as 100 minus the unemployment rate against the wage share, compensation of employees over output at current prices. They are Hamiltonian-based in that each fitted matrix is split, as in a port-Hamiltonian system, into a part that rotates the state and a part that dissipates it. The decay interval of a plane and its share of draws with positive semidefinite dissipation came from 500 bootstrap draws that resampled economies.

A surrogate check measured how much rotation and decay the smoothing alone produces: within each economy, the second series of a plane was shifted cyclically against the first by a random offset of at least eight quarters, twice the width of the moving average, a shift that keeps the smoothing and autocorrelation of each series but breaks their alignment. Surrogate data testing compares a statistic of the data with its distribution over constructed series that match the data but lack the property under test~\cite{lancaster2018surrogate}. The surrogate share of a plane is the fraction of 500 such draws whose rotation is at least as large in absolute value as the observed rotation. A further check on the same draws recorded the share whose smallest eigenvalue of the dissipation matrix was at least the observed one, and the port-Hamiltonian reading counts as distinguished from smoothing only when that share is below $0.05$, the significance level used throughout. The planes were also fitted within Europe, the Balkans and Latin America, with the same 500 surrogate draws, and on each economy alone, where every admissible shift served once as a surrogate and the false discovery rate was controlled over the 72 fits. These fits by group and by economy were added once the results were known.

To relate the planes to the forecasts, each plane with more than ten economies, fitted through 2022, gave at every held-out origin the change of unemployment that it implies over four quarters. Its Spearman correlation with three quantities was taken over the trajectories: the attribution of PSANH to the own unemployment history at four quarters, the change that PSANH forecasts and the observed change, with 95\% intervals and two-sided $p$-values from 2,000 resamples of economies, and the false discovery rate controlled over the nine correlations~\cite{benjamini1995fdr}. All these draws used generator seed zero.

The local biplot reads the forecasts as whole trajectories, the four forecasts that PSANH issued from one origin, 252 in the held-out window. The level of a trajectory is the mean of its four forecasts and its shape the forecast at four quarters minus the forecast at one quarter, and both were attributed to the input groups. Shapley values are linear in the attributed output, so the group values followed from those of each horizon as
\begin{equation}
\varphi^{\mathrm{lev}}_{j}=\frac{1}{4}\sum_{h=1}^{4}\varphi_{j,h},\qquad \varphi^{\mathrm{shp}}_{j}=\varphi_{j,4}-\varphi_{j,1},
\label{eq:trajshap}
\end{equation}
where $\varphi_{j,h}\in\mathbb{R}$ is the Shapley value of Equation~\ref{eq:shap} for input group $j\in N$ at horizon $h$, and $\varphi^{\mathrm{lev}}_{j}$ and $\varphi^{\mathrm{shp}}_{j}$ are the group values of the level and of the shape.

The UMAP-based local biplot of Pérez-Rosero et al.~\cite{perezrosero2025biplots} was applied to these attribution vectors instead of the raw inputs, so that each arrow was an input group: a trajectory was a point of 16 values, the level and the shape attribution of the eight input groups other than country identity, left out so that the points were not sorted by economy. UMAP embedded the points in two dimensions with a minimum distance of $0.75$, eight neighbours, the rounded half square root of the 252 trajectories, and the Euclidean metric, the values and rules of that study. K-means, with ten initialisations, clustered the embedding, and the count between three and six with the largest mean silhouette, how much closer a trajectory lies to its own cluster than to the nearest other one, was kept, as in that study. Each cluster received a biplot of its centred attribution matrix, aligned to the embedding by an affine map, whose arrows are led by the three input groups with the largest variance-weighted loadings. The agreement of the clusters with Europe, the Balkans and Latin America was measured by the adjusted mutual information, the mutual information corrected for the agreement that chance alone gives, which suits a reference partition of unbalanced groups with small ones~\cite{romano2016adjusting}. Its null followed a block form of the permutation model for such corrections~\cite{vinh2010information}: 9,999 relabellings that permute whole economies, drawn, like the K-means starts, with generator seed zero.

The layout was repeated for UMAP seeds 0 to 4, of which seed 0 is the one drawn, and each time its trustworthiness at 8 neighbours was recorded, which asks whether samples that appear similar in a visualization are really similar~\cite{kaski2003trustworthiness}. It was drawn once from the attribution of the whole of PSANH and once from that of its network alone, without the contributions of the seasonal model, since that model reads only two of the nine input groups and would hide what the network does with the others; for the same reason the shares join those two groups in one row. The forecast examples, in turn, show the eight-quarter input window, the realized outcomes and the forecasts of PSANH, SARIMA and the pooled LSTNet, with the 90\% intervals and the path band of PSANH. Finally, all forecasters were refitted for 2026 under the same rules and scored on the targets of 2026 Q1 to Q3 observed in the download. This window holds no whole path and was also read during development, so it only shows the order of the forecasters on later quarters.

Three further readings of PSANH are by economy, by episode and against official projections. The first converts the one-quarter error of each economy into thousands of persons by holding the labour force at its observed 2023 to 2025 mean.  The second reads the error by episode, which separates abrupt rises in unemployment from calm periods: the Great Recession (2008 Q1 to 2009 Q4), the euro-area debt crisis (2011 Q1 to 2013 Q4), the calm years 2014 to 2019, the pandemic (2020 Q1 to 2021 Q4) and the held-out years. The folds 2012 to 2022 are those on which PSANH was developed, and the folds 2008 to 2011 were fitted for this reading with the same settings and three seeds; paired differences resample quarters and, separately, economies, 2,000 draws each. The third compares the change of the annual mean rate from year $Y-1$ to year $Y$, for 2023 to 2025, with the April (year $Y$) and October (year $Y-1$) projections of the IMF World Economic Outlook, whose unemployment forecasts earlier work has assessed~\cite{an2019forecasts}, over the 27 economies that it covers. The annual value of PSANH is the mean of its four forecasts from the last quarter of $Y-1$ minus the observed mean of $Y-1$, and the change of the Fund is its projection for year $Y$ minus the value for $Y-1$ in the same vintage, with paired differences over 2,000 bootstrap draws of economies. The local linear model, the ridge, the pooled LSTNet, the seasonal naive and persistence are read in the same way.

Leakage was controlled by the rule of Section~\ref{sec:partition}. The standardization statistics, the seasonal-naive scale of the loss, the pandemic weight, the data-driven seasonal start, and the choice of ridge penalty and epoch count used only values dated before the test year. The conformal calibration residuals are the errors of earlier forecasts whose outcome was already observed at the origin, so no value dated after the origin enters a forecast or its interval.

The code ran on Python 3.14.10 with NumPy 2.5.5, SciPy 1.18.1 and PyTorch 2.15.0 in its CPU build, the per-country comparators were fitted by the project's own NumPy code, with statsmodels 0.15.0 as a reference implementation, scikit-learn 1.10.0 fitted the gradient boosting, and umap-learn 0.6.1 computed the local biplot. Only the CPU was used, on 24 logical cores. The code was written and run with the help of AI agents, as declared at the end of the paper, and was checked by the authors.

\section{Results and Discussion}\label{sec:results-and-discussion}
\subsection{Pooled hybrid forecaster: illustrative forecasts and accuracy by horizon}\label{sec:rd-accuracy}

\begin{figure}[t]
\centering
\includegraphics[width=\textwidth]{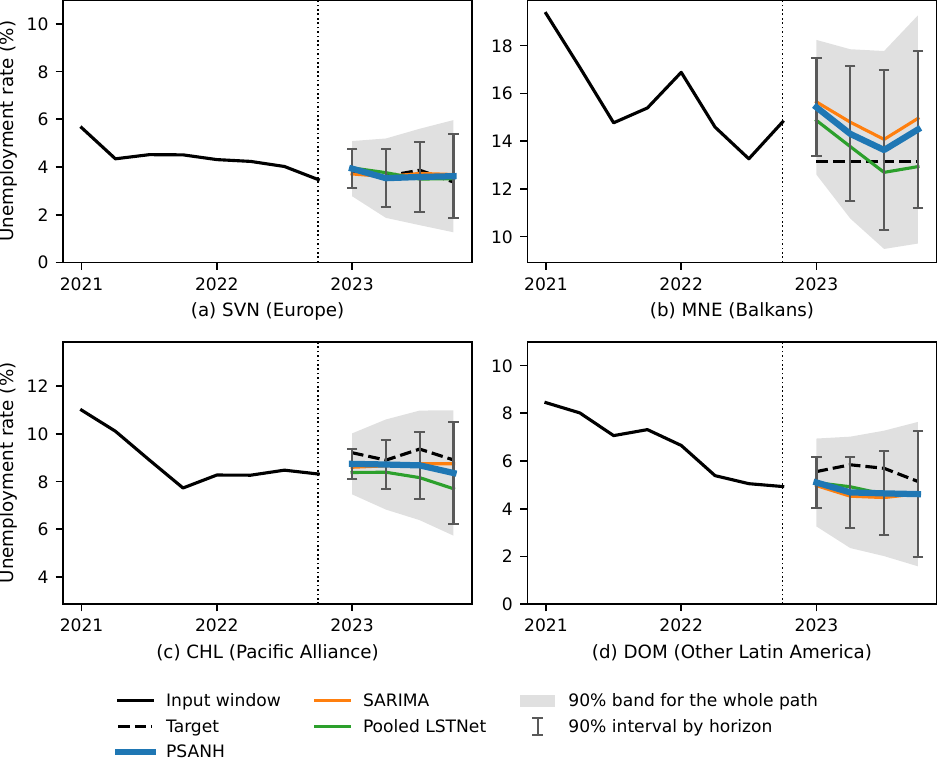}
\caption{Unemployment-rate paths (\%) from a common forecast origin, with the 90\% interval of each horizon and the 90\% band for the whole path of PSANH.}
\label{fig:rd-examples}
\end{figure}

Single forecasts show how PSANH behaves before its errors are averaged. Figure~\ref{fig:rd-examples} traces four forecast paths issued from the last quarter of 2022, one economy per group; solid black shows the input window and dashed black the outcomes. PSANH lies between its two halves by construction, so its line stays close to that of SARIMA wherever the network agrees with the seasonal model, as in panels (a) and (d). In panels (c) and (d) the three forecasts stay below the observed rate over the four quarters, and in Chile pooled LSTNet is the furthest from it. In panel (b) the source repeats one rate for Montenegro across the year, yet the three forecasts keep a seasonal bend that the target does not show. Trend tracking and alignment with observed levels have also been distinguished in an LSTNet application to United States industry employment~\cite{nelsonarcher2025lstnet}.

The bars of Figure~\ref{fig:rd-examples} are the separate 90\% intervals of Equation~\ref{eq:gcp} and the shaded area is the band of Equation~\ref{eq:band}. The band is the wider of the two at every quarter of the four panels, since it is built to hold the four outcomes at once. Its width differs between economies because each error is scaled by the errors usual in its group, which are largest in the Balkans.

\begin{figure}[t]
\centering
\includegraphics[width=\textwidth]{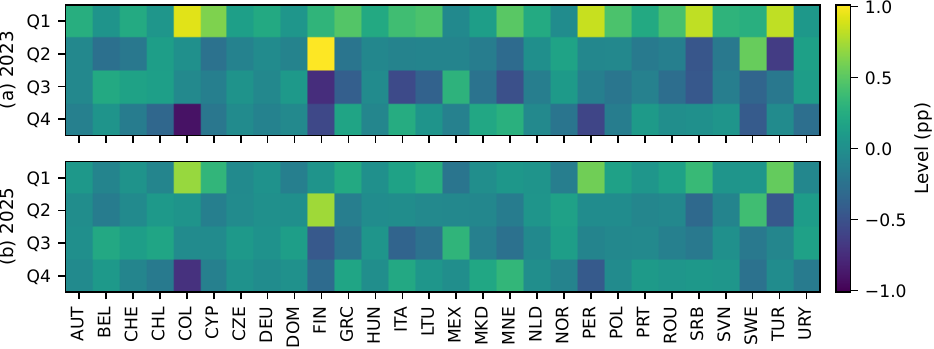}
\caption{Learned seasonal levels of the network of PSANH in the first and the last held-out fold, in percentage points (pp); columns are economies and rows are calendar quarters.}
\label{fig:rd-profiles}
\end{figure}

Figure~\ref{fig:rd-profiles} shows how the seasonal component of PSANH's network distributes levels across quarters and economies. The first-quarter row is positive for most economies in both panels, while Finland peaks in the second quarter and drops in the third (FIN column). Colombia, Peru, Serbia and Turkiye hold the strongest first-quarter levels in 2023, and the same columns stand out in 2025 with smaller values. The forecast uses the difference between the levels of two quarters, so the signs describe a profile within the year and not a drift.

Over all the held-out forecasts, PSANH has the lowest error of the eight forecasters in both views of accuracy by horizon, 0.300~pp at one quarter and 0.399~pp over the whole path (MAE columns of Table~\ref{tab:rd-mae}). Along the path its error is also the lowest of the eight at each quarter, though at four quarters the ridge comes close, with 0.490 against 0.488~pp (last four columns). The ranks agree with the means: PSANH holds the best mean rank in each view, 2.79 and 2.96, and the Friedman test rejects equal ranks in both, with $p<0.001$ at one quarter and $p=0.004$ over the path. A lead in the mean is not yet a difference from every comparator, which is what the paired tests of PSANH against each of them ask.

\begin{table}[t]
\centering\footnotesize
\caption{Held-out error in the two views, 2023 to 2025, with the mean ranks and the $p$-values of the paired Wilcoxon signed-rank tests of PSANH against the forecaster of each row. Bold marks the lowest MAE among the forecasters above the rule.}
\label{tab:rd-mae}
\vspace{4pt}
\setlength{\tabcolsep}{3.2pt}
\begin{tabular}{@{}lrrrrrrrrrr@{}}
\toprule
& \multicolumn{3}{c}{One quarter} & \multicolumn{3}{c}{Whole path} & \multicolumn{4}{c}{MAE along the path} \\
\cmidrule(lr){2-4}\cmidrule(lr){5-7}\cmidrule(l){8-11}
Forecaster & MAE & Rank & \shortstack[r]{$p$-value\\vs.\ PSANH} & MAE & Rank & \shortstack[r]{$p$-value\\vs.\ PSANH} & $h=1$ & $h=2$ & $h=3$ & $h=4$ \\
\midrule
PSANH & \textbf{0.300} & 2.79 & -- & \textbf{0.399} & 2.96 & -- & \textbf{0.301} & \textbf{0.376} & \textbf{0.431} & \textbf{0.488} \\
SARIMA$^{a}$ & 0.328 & 3.64 & 0.060 & 0.449 & 4.14 & 0.056 & 0.325 & 0.414 & 0.487 & 0.571 \\
Gradient boosting & 0.325 & 3.07 & 0.194 & 0.493 & 4.71 & 0.056 & 0.339 & 0.470 & 0.522 & 0.642 \\
Pooled LSTNet & 0.368 & 4.71 & 0.002 & 0.457 & 4.46 & 0.038 & 0.388 & 0.461 & 0.487 & 0.494 \\
Pooled ridge & 0.367 & 4.29 & 0.010 & 0.461 & 4.07 & 0.035 & 0.390 & 0.478 & 0.486 & 0.490 \\
Local linear & 0.358 & 4.54 & 0.006 & 0.543 & 5.32 & 0.015 & 0.355 & 0.473 & 0.616 & 0.727 \\
Seasonal naive & 0.543 & 6.64 & $<0.001$ & 0.531 & 4.82 & 0.017 & 0.552 & 0.525 & 0.518 & 0.527 \\
Persistence & 0.449 & 6.32 & $<0.001$ & 0.531 & 5.50 & $<0.001$ & 0.469 & 0.563 & 0.566 & 0.527 \\
\midrule
PSANH's network alone & 0.330 & -- & 0.016$^{b}$ & 0.422 & -- & 0.126$^{b}$ & 0.340 & 0.410 & 0.457 & 0.482 \\
Network with highway & 0.324 & -- & 0.038$^{b}$ & 0.423 & -- & 0.060$^{b}$ & 0.334 & 0.414 & 0.461 & 0.482 \\
Boosting and SARIMA & 0.296 & -- & 1.000$^{b}$ & 0.424 & -- & 0.264$^{b}$ & -- & -- & -- & -- \\
LSTNet and SARIMA & 0.323 & -- & 0.115$^{b}$ & 0.410 & -- & 0.316$^{b}$ & -- & -- & -- & -- \\
Ridge and SARIMA & 0.324 & -- & 0.264$^{b}$ & 0.427 & -- & 0.022$^{b}$ & -- & -- & -- & -- \\
\bottomrule
\end{tabular}
\par\smallskip\raggedright\textit{Note:} MAE is in percentage points (pp), over 336 cells at one quarter and 252 paths; $h$ is in quarters and Rank averages 28 economies. A $p$-value below 0.05 marks a significant difference between PSANH and the row, with Holm's correction over seven comparisons. $^{a}$~324 cells, 240 paths. $^{b}$~Not corrected. A dash: not computed.
\end{table}

\begin{figure}[t]
\centering
\includegraphics[width=\textwidth]{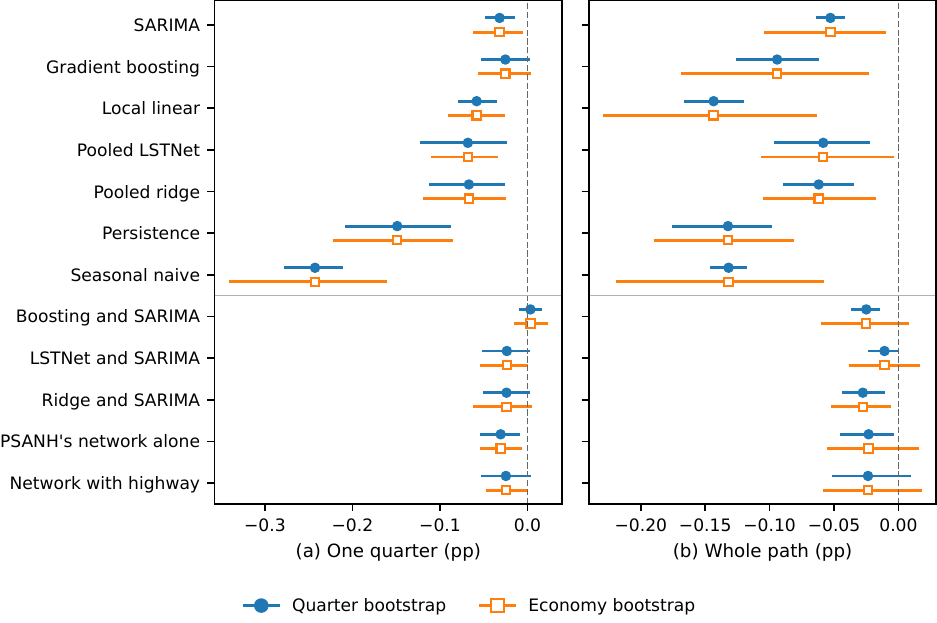}
\caption{Paired differences in absolute error, PSANH minus the forecaster of each row, in percentage points (pp), (a) at one quarter and (b) over the whole path. Points are means and whiskers two-sided 95\% intervals from the quarter and the economy bootstrap; values to the left of zero favour PSANH, an interval that excludes zero marks a significant difference at the 0.05 level, uncorrected, and the rows below the rule are controls.}
\label{fig:rd-contrasts}
\end{figure}

Figure~\ref{fig:rd-contrasts} places PSANH below every other forecaster at one quarter (panel (a)) and over the whole path (panel (b)). In both views the Wilcoxon tests separate it from five of the seven: pooled LSTNet, the ridge, the local linear model and the two simple references ($p$-value columns of Table~\ref{tab:rd-mae}). PSANH also has the lower mean error against SARIMA and gradient boosting, but the tests do not separate it from them: the corrected $p$-values are 0.060 and 0.194, in that order, at one quarter and 0.056 for both over the path. The mean differences from SARIMA in both views, and from gradient boosting over the path, have both bootstrap intervals below zero (Figure~\ref{fig:rd-contrasts}), without a correction for several comparisons.

Three checks leave this reading almost unchanged. The paired $t$-test gives the same verdicts except for pooled LSTNet over the path, where the $p$-value is 0.071; that advantage is narrow under the Wilcoxon test too, since its corrected $p$-value of 0.038 would be 0.051 with one more comparison. Without Montenegro, whose 2023 rates repeat one value in the source, the same five forecasters stay separated, with corrected $p$-values of at most 0.009 at one quarter and 0.019 over the path. On the cells and paths that SARIMA can forecast, PSANH has 0.296 and 0.396~pp, close to its errors on the full set.

The rows below the rule of Table~\ref{tab:rd-mae} ask what each part of PSANH adds. Its network alone reaches 0.422~pp over the path and SARIMA alone 0.449~pp, and their average has a lower mean than either, except at four quarters, where the network alone has 0.482~pp against 0.488~pp. PSANH is separated from its network alone at one quarter (uncorrected $p$-value of 0.016) and not over the path (0.126). Averaging with the seasonal model also helps the other pooled forecasters: pooled LSTNet moves from 0.457 to 0.410~pp, the ridge from 0.461 to 0.427~pp and gradient boosting from 0.493 to 0.424~pp. PSANH keeps the lowest path error of the four averages, but only the difference from the averaged ridge has an uncorrected $p$-value below 0.05, and at one quarter averaged boosting is slightly lower (0.296~pp). As the evidence on combined forecasts in Section~\ref{sec:related-work} suggests, PSANH has a lower mean error than its network alone in both views. At one quarter the network alone has 0.330~pp, slightly above gradient boosting (0.325~pp) and SARIMA (0.328~pp). Averaged pooled LSTNet is not separated from PSANH, so the gain is credited to the combination and not to the network alone.

The second control of Table~\ref{tab:rd-mae} keeps LSTNet's autoregressive highway in place of the linear skip. On the origins of 2012 to 2018, used for the choice, the skip had the lower path error, 0.554 against 0.582~pp. Later years did not confirm a gain. On the origins of 2019 to 2022 the path error was 0.918~pp for PSANH and 0.924~pp for the network with the highway alone, a difference whose 95\% interval includes zero, and that network had the lower one-quarter error, 0.528 against 0.540~pp. On 2023 to 2025 the two networks have almost the same path error without the average (0.422 and 0.423~pp), and at one quarter the highway is slightly lower (0.324 against 0.330~pp).

On the first targets of 2026 PSANH had the lowest error of the eight at one and two quarters, 0.306 and 0.333~pp, and the fifth lowest at three, 0.376~pp against 0.292~pp for the ridge (2026 rows of Table~\ref{tab:rd-episodes}). These readings rest on 73, 46 and 20 cells and carry no test, so this order is only indicative.
\subsection{Seasonal profile stability and interval calibration}

Two contributions act around the point forecast: the data-driven starting levels of the seasonal profiles and the group-conditional calibration of the intervals. On the folds of 2012 to 2022 without 2020 and 2021, starting the seasonal levels from the data instead of flat lowered the error of PSANH over the whole path by 0.021~pp across the 28 economies (row All 28 of 2012--2022 in Table~\ref{tab:rd-seasonal}). With those two folds the reduction is 0.036~pp, and in both cases both intervals lie below zero. On 2023 to 2025 the difference has the same sign, $-0.009$~pp in both views, and its intervals include zero. The network alone, without the average, follows the same pattern: the path difference is $-0.053$~pp on the earlier folds, with an interval over economies below zero, and $-0.015$~pp on 2023 to 2025, with one that includes it.

The profiles of Figure~\ref{fig:rd-profiles} do not depend on the seed. In the folds of 2023, 2024 and 2025 the lowest correlation between two seeds is 1.000, 0.999 and 0.981 with the data start, and 0.995, 0.998 and 1.000 with the zero start (last rows of Table~\ref{tab:rd-seasonal}). All of them lie above the 0.9 threshold, so the stability is not credited to the data start.

\begin{table}[t]
\centering\footnotesize
\caption{Error of PSANH, in percentage points (pp), with the data start of the seasonal levels minus its error with a zero start, and stability of the levels across seeds.}
\label{tab:rd-seasonal}
\vspace{4pt}
\setlength{\tabcolsep}{3.5pt}
\begin{tabular}{@{}llrrrrrr@{}}
\toprule
& & \multicolumn{3}{c}{One quarter} & \multicolumn{3}{c}{Whole path} \\
\cmidrule(lr){3-5}\cmidrule(l){6-8}
Folds & Economies & Diff. & Economy & Quarter & Diff. & Economy & Quarter \\
\midrule
2023--2025 & Five & $-0.036$ & $[-0.119, 0.035]$ & $[-0.094, 0.025]$ & $-0.030$ & $[-0.082, 0.016]$ & $[-0.062, 0.005]$ \\
 & All 28 & $-0.009$ & $[-0.028, 0.004]$ & $[-0.024, 0.005]$ & $-0.009$ & $[-0.022, 0.001]$ & $[-0.020, 0.001]$ \\
2012--2022$^{a}$ & Five & $-0.039$ & $[-0.072, -0.006]$ & $[-0.083, 0.002]$ & $-0.014$ & $[-0.029, 0.001]$ & $[-0.041, 0.010]$ \\
 & All 28 & $-0.009$ & $[-0.020, 0.000]$ & $[-0.019, 0.000]$ & $-0.021$ & $[-0.036, -0.009]$ & $[-0.034, -0.010]$ \\
\midrule
\multicolumn{8}{@{}l}{Lowest correlation of the levels between two seeds in the folds of 2023, 2024 and 2025:} \\
\multicolumn{8}{@{}l}{\quad data start 1.000, 0.999 and 0.981; zero start 0.995, 0.998 and 1.000} \\
\bottomrule
\end{tabular}
\par\smallskip\raggedright\textit{Note:} Negative values favour the data start. Economy and Quarter are two-sided 95\% bootstrap intervals. Five are Finland, Colombia, Turkiye, Peru and Serbia. $^{a}$~Without the folds of 2020 and 2021.
\end{table}

The second contribution concerns the intervals. At a nominal 90\%, those of PSANH covered 97.6\% of the outcomes with a mean width of 2.84~pp (row All of Table~\ref{tab:rd-coverage}). For the next quarter they are close to nominal, with a coverage of 94.9\% and a width of 1.84~pp, and both grow with the horizon, up to 100\% and 3.95~pp at four quarters (rows All at $h=1$ and $h=4$). Over all horizons only the Pacific Alliance falls inside the 85 to 95\% range (0.923); the other three groups are above it, and the Balkans have the widest intervals (5.50~pp). At one quarter the Pacific Alliance has a coverage of 87.5\% and the other groups lie between 95.6 and 100\% (column $h=1$). The widths come from earlier errors that include the pandemic quarters, and overcoverage is consistent with that mismatch between calibration and evaluation, since the exact guarantee needs the exchangeable errors that time series do not offer (Section~\ref{sec:materials-and-methods}). The group condition brings coverage closer to the nominal level than calibration by horizon alone, 0.976 against 0.985, but its interval score is slightly higher, that is worse (last row), so it adds no measured gain in the score.

The band for the whole path held the four outcomes of 99.2\% of the paths, against 94.0\% for the four separate intervals (row All). It answers the question of a user who reads the year as a whole. On these years the separate intervals, narrower on average, already held more than 90\% of the paths, so the extra coverage of the band was not needed.

\begin{table}[t]
\centering\footnotesize
\caption{Coverage, width and score of the nominal 90\% intervals of PSANH, and coverage and width of its path band.}
\label{tab:rd-coverage}
\vspace{4pt}
\setlength{\tabcolsep}{3.8pt}
\begin{tabular}{@{}lrrrrrrrrr@{}}
\toprule
& \multicolumn{5}{c}{Intervals by horizon} & \multicolumn{4}{c}{Whole paths} \\
\cmidrule(lr){2-6}\cmidrule(l){7-10}
Group & Outcomes & Coverage & $h=1$ & Width & Score & Paths & In band & Width & In intervals \\
\midrule
Europe & 798 & 0.982 & 0.956 & 2.47 & 2.55 & 171 & 0.988 & 3.55 & 0.942 \\
Balkans & 126 & 0.992 & 0.972 & 5.50 & 5.53 & 27 & 1.000 & 7.48 & 0.963 \\
Pacific Alliance & 168 & 0.923 & 0.875 & 2.40 & 2.70 & 54$^{a}$ & 1.000 & 4.25 & 0.926 \\
Other Latin America & 84 & 1.000 & 1.000 & 3.26 & 3.26 & $^{a}$ &  &  &  \\
\midrule
All & 1,176 & 0.976 & 0.949 & 2.84 & 2.94 & 252 & 0.992 & 4.12 & 0.940 \\
All at $h=1$ & 336 & 0.949 & 0.949 & 1.84 & 2.09 & -- & -- & -- & -- \\
All at $h=4$ & 252 & 1.000 & -- & 3.95 & 3.95 & -- & -- & -- & -- \\
All, by horizon alone & 1,176 & 0.985 & -- & 2.81 & 2.90 & -- & -- & -- & -- \\
\bottomrule
\end{tabular}
\par\smallskip\raggedright\textit{Note:} Widths and interval scores are means in percentage points (pp), and a lower score is better. Column $h=1$ is the coverage at one quarter; In band and In intervals are the shares of paths with all four outcomes inside the band and inside the four intervals. $^{a}$~Both Latin American groups. A dash: not reported.
\end{table}

\subsection{Post-hoc economic lenses for phase planes of observable cycles and Shapley attribution}\label{sec:rd-lenses}

\begin{figure}[t]
\centering
\includegraphics[width=\textwidth]{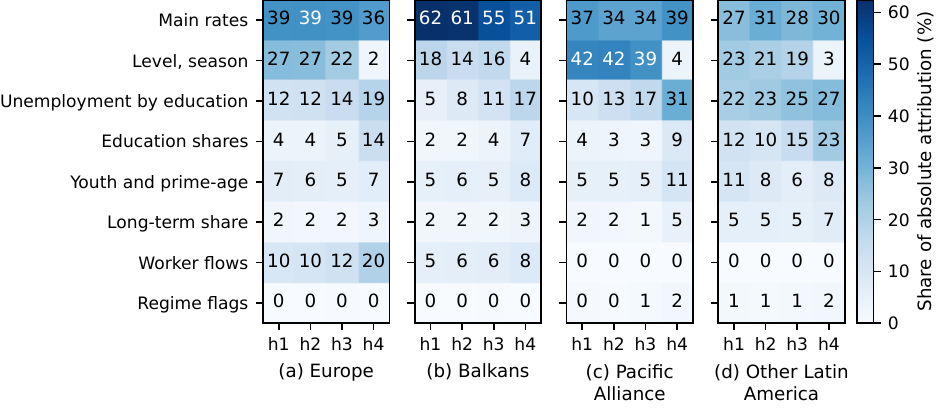}
\caption{Share of the absolute group Shapley attribution of PSANH on held-out forecasts (\%), by input group, horizon and economy group. The first row joins the unemployment history with participation and employment.}
\label{fig:rd-shares}
\par\smallskip{\footnotesize\raggedright\textit{Note:} At one to four quarters the mean absolute baseline is 0.21, 0.24, 0.28 and 0.16 percentage points, and the mean absolute change that PSANH forecasts is 0.38, 0.47, 0.45 and 0.24.\par}
\end{figure}

Figure~\ref{fig:rd-shares} shows how PSANH's held-out forecasts divide among the input groups. The contributions of the groups add up exactly, up to a rounding of at most $1.4\times10^{-14}$~pp, to the forecast minus a baseline, the forecast with every group missing. The baseline is between half and two thirds of the size of the change that PSANH forecasts (figure note). The unemployment history and participation with employment, called the main rates below, are shown together, because the seasonal model reads only those two and their contributions can offset each other, most of all in North Macedonia. Together they lead in Europe and the Balkans at every horizon (panels (a) and (b)). In the Pacific Alliance the level and season of the country come first up to three quarters, with 42, 42 and 39\% (panel (c)), and in the other Latin American economies the main rates hold 27 to 31\% and unemployment by education 22 to 27\% (panel (d)). The country row falls to between 2 and 4\% at four quarters, where the seasonal shift cancels by construction, and the education groups take its place. Unemployment series are highly non-stationary, as the forecasting review of Section~\ref{sec:related-work} describes, so a large share can reflect a long-run trend and not a cause, and a large share of the country row can likewise reflect lasting differences between economies.

Table~\ref{tab:rd-faithfulness} tests whether each pooled forecaster leans on the groups that its attribution ranks first, without the average and with it, so that each one is read against others built in the same way. Without the average, PSANH's network has the highest ratio of the four in both views, with one, two or three groups masked: masking its first group moves the forecast 7.19 times as much as masking another at one quarter and 5.24 times over the path (upper rows).

The average raises the first-group ratio of the four (lower rows of Table~\ref{tab:rd-faithfulness}), since the seasonal model reads only two of the nine groups. PSANH then has 7.29 and 6.58, below the averaged ridge, with 8.78 and 7.81, and above the other two averages. With two or three groups the ratios of the averages fall to between 0.76 and 1.52, and the intervals of PSANH include one in both views. This comes from a single economy. In North Macedonia the two groups of main rates contribute to PSANH's one-quarter forecast with opposite signs and nearly offset each other, so masking both cancels most of the change. In the seasonal model a masked series stands at its past mean, which for the unemployment of that country lies far above its level at the end of 2022, a likely reason. Without that economy, set apart after its attributions were seen, every ratio of PSANH lies above one, the lowest at 1.37 with an interval of $[1.04, 1.71]$.

The test uses the masks of the attribution, so it checks that the attribution and the response of the forecast agree and is not independent evidence. The attributions of PSANH are also nearly the same from one seed to another, with a cosine of 0.98 and 0.99, and of 0.93 and 0.97 for its network alone (Seeds columns of Table~\ref{tab:rd-faithfulness}). Those of pooled LSTNet reach 0.47 and 0.59, and 0.78 and 0.84 once averaged. That agreement of the network is consistent with a skip that starts from a ridge fit.

\begin{table}[t]
\centering\footnotesize
\caption{Faithfulness and seed agreement of the attributions of the pooled forecasters. Bold marks the highest ratio of each column within each part.}
\label{tab:rd-faithfulness}
\vspace{4pt}
\setlength{\tabcolsep}{3.5pt}
\begin{tabular}{@{}lrrrrrrrr@{}}
\toprule
& \multicolumn{4}{c}{One quarter} & \multicolumn{4}{c}{Whole path} \\
\cmidrule(lr){2-5}\cmidrule(l){6-9}
Forecaster & Top one & Two & Three & Seeds & Top one & Two & Three & Seeds \\
\midrule
\multicolumn{9}{@{}l}{\textit{Without the average}} \\
PSANH's network & \textbf{7.19} [5.91, 8.72] & \textbf{2.78} & \textbf{2.09} & 0.93 & \textbf{5.24} [4.44, 6.26] & \textbf{2.57} & \textbf{1.94} & 0.97 \\
Pooled ridge & 5.38 [5.00, 5.75] & 2.44 & 1.94 & -- & 4.81 [4.40, 5.20] & 2.25 & 1.92 & -- \\
Gradient boosting & 4.54 [4.16, 4.96] & 2.11 & 1.60 & -- & 3.81 [3.40, 4.23] & 2.38 & 1.88 & -- \\
Pooled LSTNet & 3.85 [3.48, 4.30] & 2.15 & 1.79 & 0.47 & 3.50 [3.23, 3.78] & 2.04 & 1.69 & 0.59 \\
\midrule
\multicolumn{9}{@{}l}{\textit{Averaged with SARIMA}} \\
PSANH & 7.29 [6.05, 7.92] & \textbf{1.52} & \textbf{1.21} & 0.98 & 6.58 [5.08, 7.40] & 1.04 & 0.87 & 0.99 \\
Pooled ridge & \textbf{8.78} [8.01, 9.75] & 1.29 & 1.03 & -- & \textbf{7.81} [6.83, 8.22] & 0.92 & 0.76 & -- \\
Gradient boosting & 6.82 [5.78, 7.42] & 1.29 & 1.03 & -- & 5.88 [4.61, 6.77] & \textbf{1.14} & \textbf{1.01} & -- \\
Pooled LSTNet & 6.82 [5.62, 7.52] & 1.34 & 1.10 & 0.78 & 5.99 [4.57, 6.95] & 1.02 & 0.85 & 0.84 \\
\bottomrule
\end{tabular}
\par\smallskip\raggedright\textit{Note:} Top one, Two and Three are deletion ratios: the mean change of the forecast when the groups ranked first are masked, over that for any other choice of as many groups; brackets hold 95\% intervals over economies. Seeds is the mean cosine between the attributions under two seeds, and a dash marks a model without seeds.
\end{table}

\begin{figure}[p]
\centering
\includegraphics[width=\textwidth]{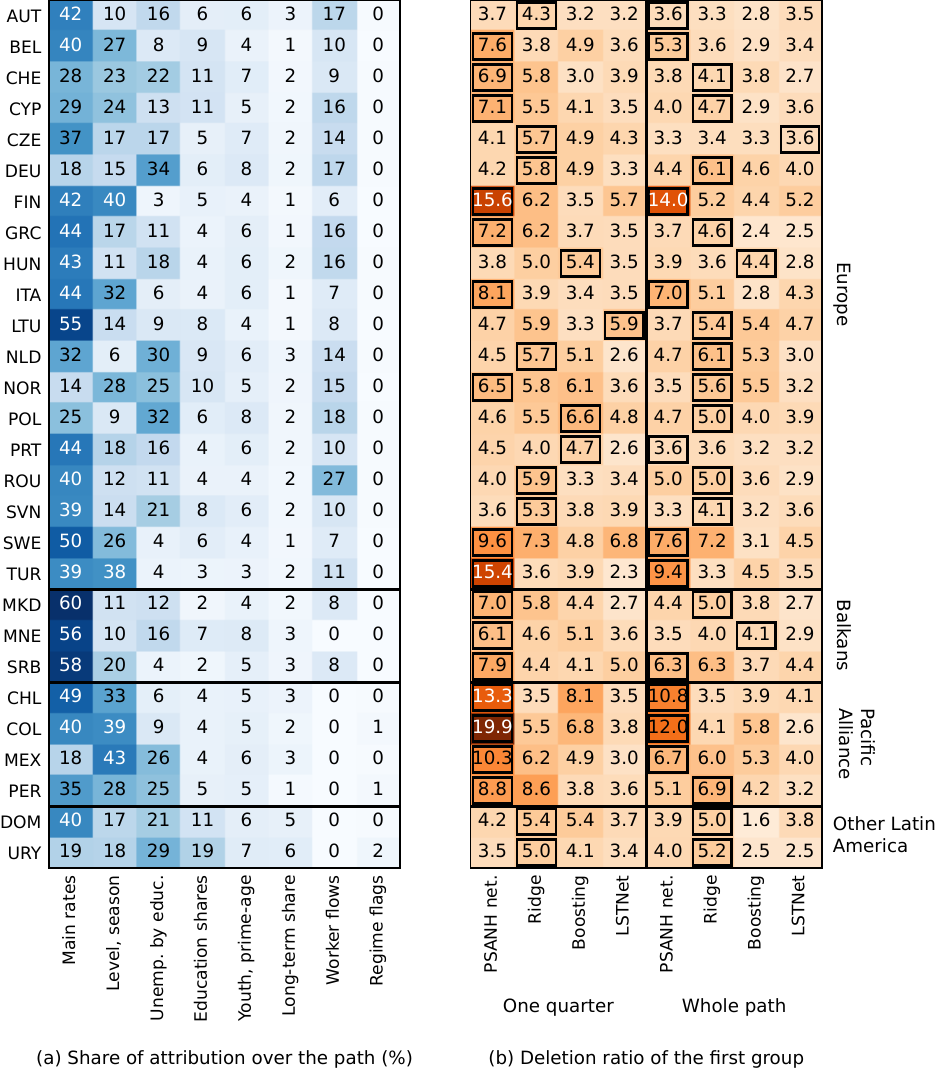}
\caption{Attribution by economy on held-out forecasts, ordered by group. Panel (a) gives the shares of PSANH and panel (b) the deletion ratio of the group ranked first without the average, with a frame on the highest of the four in each view.}
\label{fig:rd-economies-map}
\par\smallskip{\footnotesize\raggedright\textit{Note:} Panel (a) joins the unemployment history with participation and employment as the main rates; panel (b) masks the nine input groups one at a time.\par}
\end{figure}

The main rates lead the path forecast in 23 of the 28 economies, unemployment by education in Germany, Poland and Uruguay, and the level and season of the country in Norway and Mexico; the share of worker flows is largest in Romania, at 27\%, where the main rates still lead (panel (a) of Figure~\ref{fig:rd-economies-map}). Panel (b) shows where the ranking of each forecaster is best borne out by its own forecasts, without the average. The ratio of PSANH's network is above that of pooled LSTNet in 24 economies at one quarter and 25 over the path, and above that of gradient boosting in 19 and 20, differences that the Wilcoxon test with Holm's correction separates ($p$-values of at most 0.002). Against the ridge it is higher in 17 and 12 economies, a difference that is not separated ($p$-values of 0.202 and 0.711). The network has the highest ratio of the four in 16 economies at one quarter and 11 over the path, among them Chile, Colombia, Mexico, Finland, Italy and Turkiye in both views, and the ridge in eight and 14, among them Germany, the Netherlands, Romania, Slovenia and Uruguay in both. Once all four are averaged with the seasonal model, PSANH is separated from pooled LSTNet over the path only ($p$-value of 0.025), and its ratio is above that of the ridge in two economies at one quarter and in none over the path, a difference in favour of the ridge ($p<0.001$ in both views). A high ratio says that one group carries the forecast and that the attribution finds it, not that the forecast is more accurate.

\begin{figure}[t]
\centering
\includegraphics[width=\textwidth]{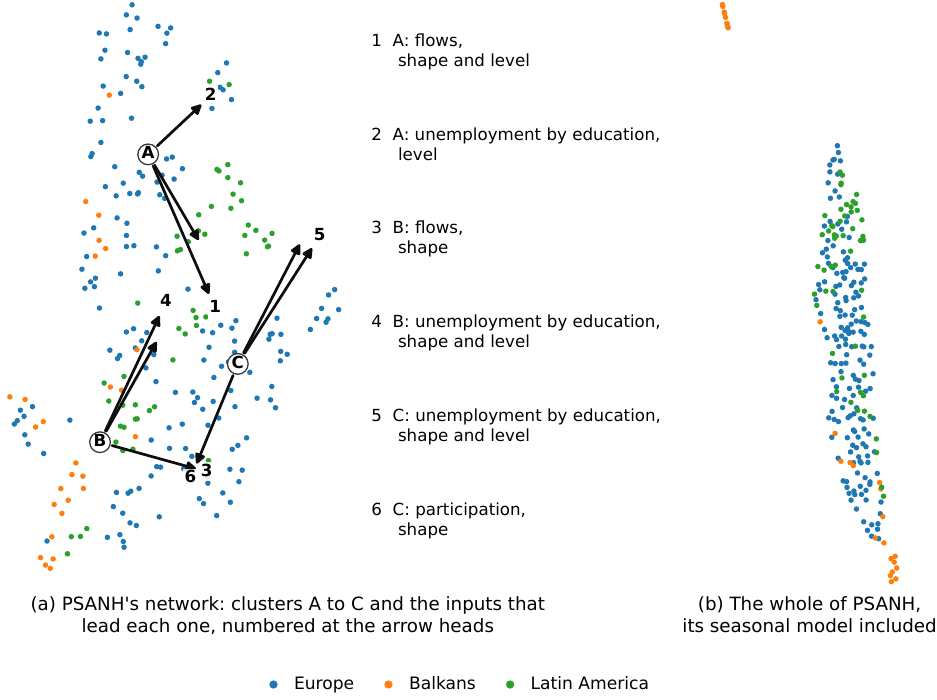}
\caption{Layout of the 252 held-out paths by their attribution vectors, coloured by group of economies. Panel (a) reads the network of PSANH, with letters for the clusters and numbered arrows for the inputs that lead each one, one number serving two arrows that point the same way; panel (b) reads the whole of PSANH.}
\label{fig:rd-ulbiplot}
\end{figure}

Figure~\ref{fig:rd-ulbiplot} reads the same attributions over whole paths with a local biplot, a two-dimensional map whose arrows name the inputs that lead each neighbourhood. The framework was applied earlier to raw inputs for Colombian unemployment (Section~\ref{sec:related-work}); the step taken here is to embed exact attributions of forecast paths. Read on the whole of PSANH (panel (b)), the map is ordered by the seasonal model: the nine paths of North Macedonia stand apart as cluster A, for the offset described above, and the clusters agree weakly with the groups of economies, beyond relabelling in the five seeds (lower rows of Table~\ref{tab:rd-clusters}). Read on the network alone (panel (a)), worker flows and unemployment by education lead the three clusters, whose match with the groups of economies is not distinguishable from relabelling in four seeds of five; the fifth gives the lowest $p$-value in the upper rows. Flows are never observed in Latin America, so a cluster led by them says nothing about its Latin American members.

\begin{table}[t]
\centering\footnotesize
\caption{Clusters of the local biplot on the 252 held-out paths, for the network half of PSANH and for the whole of it (seed 0).}
\label{tab:rd-clusters}
\vspace{4pt}
\setlength{\tabcolsep}{4pt}
\begin{tabular}{@{}llrrrrl@{}}
\toprule
Attribution read & Cluster & Paths & Europe & Balkans & Latin America & Leading input group \\
\midrule
PSANH's network & A & 89 & 66 & 6 & 17 & Worker flows \\
 & B & 84 & 44 & 21 & 19 & Worker flows \\
 & C & 79 & 61 & 0 & 18 & Unemployment by education \\
& \multicolumn{6}{l}{Agreement with the groups over five seeds: 0.06 to 0.26, relabelling $p$-value 0.001 to 0.334} \\
\midrule
Whole of PSANH & A & 9 & 0 & 9 & 0 & Participation and employment \\
 & B & 141 & 97 & 1 & 43 & Unemployment history \\
 & C & 102 & 74 & 17 & 11 & Participation and employment \\
& \multicolumn{6}{l}{Agreement with the groups over five seeds: 0.17 to 0.23, relabelling $p$-value 0.004 to 0.013} \\
\bottomrule
\end{tabular}
\par\smallskip\raggedright\textit{Note:} Agreement is the adjusted mutual information between the clusters and Europe, the Balkans and Latin America. The $p$-value tests it against random relabellings of the economies: the agreement is significant when the $p$-value is below 0.05. The trustworthiness of the ten layouts lies between 0.94 and 0.95.
\end{table}

\begin{figure}[t]
\centering
\includegraphics[width=\textwidth]{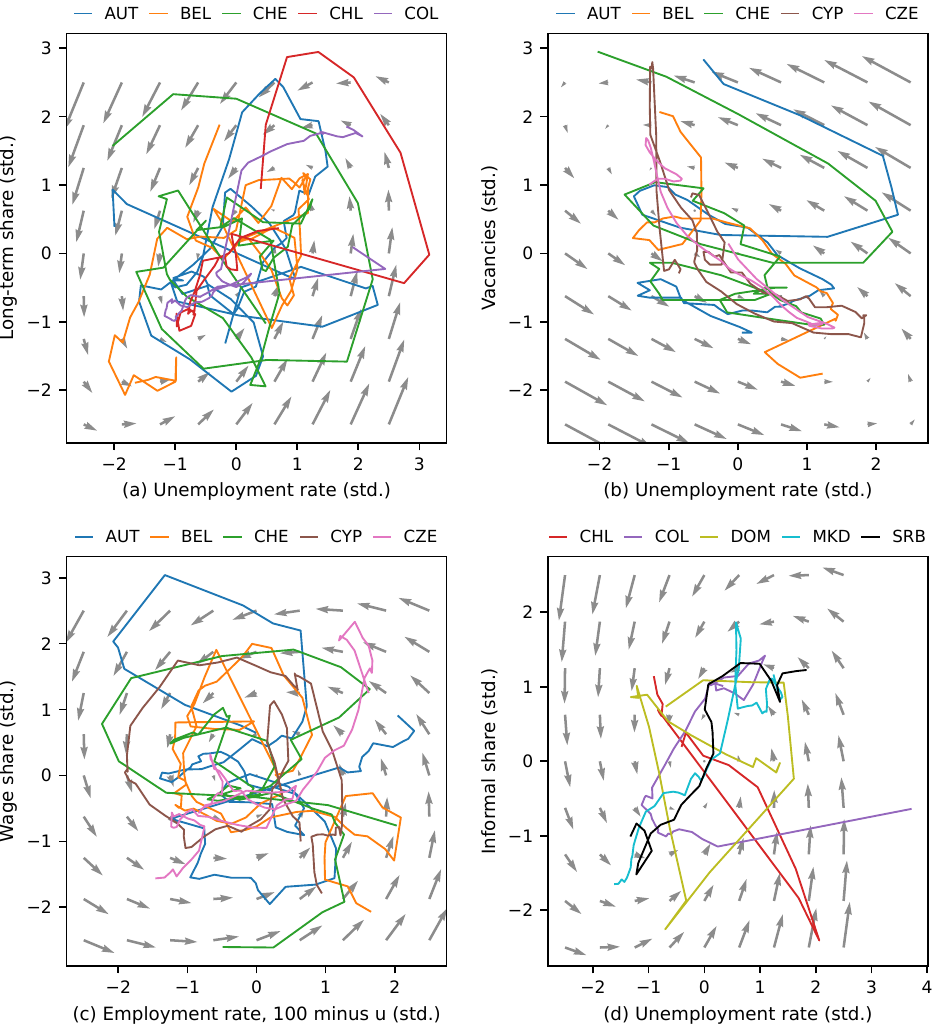}
\caption{Phase planes of four-quarter moving averages through 2022, standardized within each economy (std.), where $u$ is the unemployment rate. Arrows show the pooled drift; each coloured path is the trajectory of one economy, drawn for the first five economies of each plane by ISO code, with one colour per economy in the four panels.}
\label{fig:rd-planes}
\end{figure}

The Hamiltonian-based phase planes of observable cycles in Figure~\ref{fig:rd-planes} show which way the observed labour-market series turn; they stand beside the forecast and do not explain it. Each plane is read as a damped rotation, since complex eigenvalues of a first-order system in two series indicate genuine oscillations~\cite{kohler2022linearvar}: the two series turn around each other while the movement dies out. In panels (a)--(d) the pooled fields turn inward. The long-term unemployment, Beveridge and Goodwin rows of Table~\ref{tab:rd-planes} have complex eigenvalue pairs with negative real parts, 24 of 26, 14 of 19 and 21 of 21 economies rotating with the pooled sign, and positive decay intervals; the informality portrait, fitted on six economies, also turns inward. In the surrogate draws no rotation reached the observed one in those three planes, so smoothing alone does not account for it.

The implied periods, 18 to 35 years (period column of Table~\ref{tab:rd-planes}), are longer than the series behind each plane, whose average length per economy is in the data column, and at most about 15\% of the amplitude would remain after one turn, so the planes describe the direction of a slow damped rotation and not a repeating cycle. The finding rests on Europe. Fitted on its economies alone, the three planes keep the criterion, with 19 of 19, 14 of 18 and 19 of 19 economies turning with the pooled sign, and no surrogate draw reaches their rotation. The other groups supply fewer than ten economies to any plane: in that of long-term unemployment four of the five Latin American economies turn the same way, and the two Balkan ones together show no spiral. Read one economy at a time, 32 of the 72 fits have a surrogate $p$-value below 0.05 and none after controlling the false discovery rate, so the turn of a single economy gives a direction and not an established cycle.

The rotation depends on how the season is removed: with calendar-year means all four planes keep a complex pair, but with quarter-of-year means taken from quarterly values only the long-term unemployment plane does, so the finding holds for averages over a year. The damping is read with more caution. The surrogate decay column of Table~\ref{tab:rd-planes} lies above the decay the observed pairs show in every plane, and the surrogates reproduce the positive semidefinite dissipation of the Goodwin and informality fits, while the other two fits are indefinite (last two columns). The split into a conserving and a dissipating part is therefore not distinguished from smoothing, while the rotation is.

\begin{table}[t]
\centering\footnotesize
\caption{Phase-plane diagnostics of four-quarter moving averages through 2022.}
\label{tab:rd-planes}
\vspace{4pt}
\scriptsize\setlength{\tabcolsep}{1.4pt}
\begin{tabular}{@{}lcccccccccc@{}}
\toprule
Plane & \shortstack{Eigenvalues\\of $A$} & \shortstack{Period\\(years)} & \shortstack{Data\\(years)} & Rotation & \shortstack{Decay\\interval} & \shortstack{PSD\\share} & \shortstack{Surrogate\\share} & \shortstack{Surrogate\\decay} & \shortstack{Smallest\\eigenvalue\\of $R$} & \shortstack{Surrogate\\dissipation} \\
\midrule
\shortstack[l]{Long-term\\unemployment} & $-0.042\pm0.089i$ & 17.7 & 16.8 & 24/26 & $[0.032,0.055]$ & 0.01 & 0.000 & $[0.052,0.057]$ & $-0.024$ & 1.000 \\
Beveridge & $-0.022\pm0.045i$ & 34.8 & 14.1 & 14/19 & $[0.009,0.038]$ & 0.02 & 0.000 & $[0.065,0.073]$ & $-0.044$ & 1.000 \\
Goodwin & $-0.023\pm0.068i$ & 23.2 & 18.8 & 21/21 & $[0.016,0.033]$ & 0.98 & 0.000 & $[0.039,0.042]$ & $+0.019$ & 0.878 \\
Informality & $-0.054\pm0.075i$ & 21.0 & 8.7 & 6/6 & $[0.020,0.098]$ & 0.77 & 0.026 & $[0.077,0.126]$ & $+0.020$ & 0.986 \\
\bottomrule
\end{tabular}
\par\smallskip\raggedright\textit{Note:} Eigenvalues and decay are per quarter; data is the mean series length. Rotation counts the economies with the pooled sign, and PSD the draws with positive semidefinite dissipation. The surrogate columns give the share of draws that reaches the rotation (a $p$-value, significant below 0.05), the 95\% decay range and the share that reaches the eigenvalue.
\end{table}

\subsection{The lenses, the errors and the economies read together}\label{sec:rd-economies}

PSANH's lower error is spread over the panel: at one quarter it is below pooled LSTNet in 21 of the 28 economies and over the path in 20, and below SARIMA in 18 in each view, counted on the cells that both forecast; the rows of Table~\ref{tab:rd-economies} show 20 at one quarter because SARIMA covers fewer cells in three of them. Against gradient boosting it is lower in 16 economies at one quarter and in 19 over the path. Table~\ref{tab:rd-economies} gives these errors by economy. Among the four forecasters listed it has the lowest group mean in the Pacific Alliance and in Europe in both views. Pooled LSTNet has it in the Balkans in both views and in the other two Latin American economies over the path, where gradient boosting leads at one quarter. The clearest losses are those of Montenegro to pooled LSTNet and of Mexico and Turkiye to SARIMA, and those of Finland, Colombia and Peru to gradient boosting, the first two over the path. For the loss of Mexico, one possible reason, which these errors do not test, is that Latin American labour markets call for country-specific parameters (Section~\ref{sec:related-work}).

\begin{table}[t]
\centering\scriptsize
\caption{Forecast error by economy, in percentage points (pp), beside the readings of the lenses. Bold marks the lowest listed error of each view in a row.}
\label{tab:rd-economies}
\vspace{4pt}
\setlength{\tabcolsep}{1.8pt}
\begin{tabular}{@{}lrrrrrrrrrlll@{}}
\toprule
& \multicolumn{4}{c}{One quarter} & \multicolumn{4}{c}{Whole path} & & \multicolumn{2}{c}{Network half} & \\
\cmidrule(lr){2-5}\cmidrule(lr){6-9}\cmidrule(lr){11-12}
Economy & PSANH & SAR. & Bst. & LST. & PSANH & SAR. & Bst. & LST. & Pers. & Cl. & Leads & Turns \\
\midrule
Colombia$^{a}$ & \textbf{0.483} & 0.830 & 0.514 & 0.922 & 0.837 & 1.471 & \textbf{0.683} & 1.015 & 123.4 & B & Education & 2/2 \\
Chile & 0.306 & 0.348 & \textbf{0.301} & 0.419 & \textbf{0.342} & 0.382 & 0.450 & 0.441 & 31.2 & B & Youth & 2/2 \\
Mexico & 0.147 & \textbf{0.088} & 0.299 & 0.196 & 0.170 & \textbf{0.089} & 0.496 & 0.258 & 90.6 & A & Education & 1/1 \\
Peru$^{a}$ & 0.482 & 0.527 & \textbf{0.362} & 0.581 & 0.476 & 0.498 & \textbf{0.390} & 0.641 & 89.4 & C & Education & -- \\
Uruguay$^{a}$ & 0.351 & 0.367 & \textbf{0.259} & 0.322 & 0.472 & 0.750 & 0.436 & \textbf{0.424} & 6.6 & A & Education & 1/2 \\
Dominican Rep. & 0.272 & 0.304 & \textbf{0.235} & 0.254 & 0.411 & 0.530 & 0.446 & \textbf{0.333} & 14.4 & C & Education & 2/2 \\
\midrule
Austria & \textbf{0.171} & 0.214 & 0.192 & 0.291 & \textbf{0.230} & 0.343 & 0.238 & 0.299 & 8.1 & C & Education & 3/3 \\
Belgium & 0.160 & 0.198 & \textbf{0.128} & 0.271 & 0.243 & \textbf{0.230} & 0.251 & 0.290 & 8.6 & A & Flows & 3/3 \\
Switzerland & \textbf{0.170} & 0.222 & 0.186 & 0.241 & 0.266 & 0.304 & \textbf{0.201} & 0.291 & 8.7 & C & Education & 3/3 \\
Cyprus & \textbf{0.216} & 0.287 & 0.358 & 0.259 & \textbf{0.377} & 0.425 & 0.938 & 0.386 & 1.1 & A & Flows & 3/3 \\
Czechia & 0.276 & 0.338 & \textbf{0.204} & 0.218 & 0.245 & 0.299 & 0.295 & \textbf{0.202} & 14.6 & A & Education & 2/3 \\
Germany & 0.171 & 0.218 & \textbf{0.162} & 0.164 & 0.237 & 0.403 & 0.237 & \textbf{0.171} & 75.6 & C & Education & 3/3 \\
Finland & 0.371 & 0.462 & \textbf{0.342} & 0.453 & 0.768 & 0.767 & \textbf{0.543} & 0.734 & 10.6 & B & Flows & 3/3 \\
Greece & \textbf{0.486} & 0.534 & 0.660 & 0.637 & \textbf{0.547} & 0.662 & 0.719 & 0.670 & 23.0 & B & Flows & 2/3 \\
Hungary & 0.178 & \textbf{0.164} & 0.180 & 0.186 & \textbf{0.182} & 0.205 & 0.228 & 0.300 & 8.7 & A & Education & 3/3 \\
Italy & 0.336 & \textbf{0.313} & 0.427 & 0.491 & 0.440 & \textbf{0.428} & 0.622 & 0.723 & 86.0 & A & Particip. & 3/3 \\
Lithuania & 0.484 & \textbf{0.464} & 0.557 & 0.684 & 0.542 & \textbf{0.451} & 0.813 & 0.879 & 7.6 & B & Education & 2/3 \\
Netherlands & 0.128 & 0.139 & \textbf{0.127} & 0.180 & \textbf{0.134} & 0.140 & 0.234 & 0.216 & 13.1 & C & Education & 3/3 \\
Norway & \textbf{0.218} & 0.270 & 0.231 & 0.224 & 0.235 & 0.334 & 0.274 & \textbf{0.211} & 6.6 & C & Education & 3/3 \\
Poland & \textbf{0.212} & 0.230 & 0.253 & 0.267 & \textbf{0.195} & 0.218 & 0.288 & 0.222 & 37.6 & A & Education & 2/3 \\
Portugal & \textbf{0.219} & 0.269 & 0.255 & 0.352 & \textbf{0.247} & 0.288 & 0.328 & 0.426 & 12.0 & A & Education & 3/3 \\
Romania & 0.279 & \textbf{0.223} & 0.269 & 0.249 & 0.445 & 0.387 & 0.403 & \textbf{0.354} & 23.0 & A & Flows & 3/3 \\
Slovenia & 0.390 & 0.346 & \textbf{0.313} & 0.410 & 0.398 & \textbf{0.345} & 0.449 & 0.456 & 4.0 & C & Education & 3/3 \\
Sweden & \textbf{0.257} & 0.285 & 0.362 & 0.350 & 0.557 & 0.496 & \textbf{0.419} & 0.701 & 14.9 & B & Flows & 3/3 \\
Turkiye & 0.349 & \textbf{0.219} & 0.305 & 0.429 & 0.393 & \textbf{0.280} & 1.122 & 0.655 & 123.4 & B & Flows & 2/2 \\
\midrule
Serbia & 0.351 & 0.523 & 0.376 & \textbf{0.335} & 0.555 & 0.944 & \textbf{0.505} & 0.585 & 11.6 & A & Flows & 3/3 \\
Montenegro & 0.669 & 0.813 & 0.805 & \textbf{0.606} & 0.991 & 1.291 & 1.228 & \textbf{0.619} & 4.3 & B & Education & 1/2 \\
North Macedonia & 0.264 & \textbf{0.243} & 0.441 & 0.312 & 0.241 & \textbf{0.222} & 0.575 & 0.306 & 2.1 & B & Education & 1/2 \\
\midrule
Pacific Alliance & \textbf{0.354} & 0.448 & 0.369 & 0.529 & \textbf{0.456} & 0.610 & 0.505 & 0.589 & -- & -- & -- & -- \\
Other Latin America & 0.311 & 0.335 & \textbf{0.247} & 0.288 & 0.442 & 0.640 & 0.441 & \textbf{0.378} & -- & -- & -- & -- \\
Europe & \textbf{0.267} & 0.284 & 0.290 & 0.335 & \textbf{0.351} & 0.369 & 0.453 & 0.431 & -- & -- & -- & -- \\
Balkans & 0.428 & 0.526 & 0.541 & \textbf{0.418} & 0.596 & 0.819 & 0.769 & \textbf{0.503} & -- & -- & -- & -- \\
\bottomrule
\end{tabular}
\par\smallskip\raggedright\textit{Note:} SAR., Bst.\ and LST.\ are SARIMA, boosting and pooled LSTNet; Pers.\ is PSANH's one-quarter error in thousands of persons; Cl.\ is the main cluster of the network, Leads its main input group, and Turns the planes, of those that cover it, that turn with the panel. $^{a}$~SARIMA forecasts fewer quarters. A dash: no value.
\end{table}

The columns of the lenses in Table~\ref{tab:rd-economies} describe three different things that meet in the economy. Shapley attribution says which inputs the network uses: country identity aside, unemployment by education leads in 18 economies and worker flows in eight, all of them European or Balkan. The biplot gathers economies whose paths are explained alike: cluster C holds eight economies led by unemployment by education, Germany, Austria and the Netherlands among them, with a mean path error near 0.30~pp, while cluster B has the largest mean path error, 0.58~pp, with Montenegro, Colombia, Finland and Greece among its members. The phase planes come from the observed series alone: most economies turn with the panel in every plane that covers them, and Montenegro, North Macedonia and Uruguay do so in one of two. Rank correlations between the change that a plane implies and what PSANH attributes, what it forecasts and what was observed were not distinguishable from zero in any of nine cases: they lie between $-0.24$ and $0.25$, and the smallest $p$-value after controlling the false discovery rate is 0.72.

The Pers.\ column of Table~\ref{tab:rd-economies} restates the one-quarter error in people, an accounting translation and not a forecast of persons. It reaches 123.4 thousand in Colombia and in Turkiye, 90.6 thousand in Mexico and 89.4 thousand in Peru, and adds to 861 thousand over the 28 economies. A projected change smaller than PSANH's own error in that economy cannot be told apart from no change and should not by itself trigger a decision.

Among the seven forecasters that Table~\ref{tab:rd-episodes} compares in every episode, PSANH had the lowest one-quarter error in every episode but the debt crisis, where the local linear model was slightly lower (0.415 against 0.419~pp). Against SARIMA the gain was largest in the pandemic, but the local linear model was nearly as accurate as PSANH there, so that gain is not credited to nonlinearity. The pandemic row is read only as an average, since single forecasts of the fold of 2021 are unstable (Section~\ref{sec:limitations}). The last rows set the change of the annual mean rate against the projections of the International Monetary Fund, over the 27 economies they cover: the error of PSANH was 0.320~pp against 0.418~pp for the April projection and 0.457~pp for the October one, and the intervals of both differences over economies exclude zero, $[-0.200, -0.005]$ and $[-0.229, -0.050]$~pp. Pooled LSTNet and the ridge, with 0.336 and 0.364~pp, are not separated from PSANH on this measure. Earlier work also found room for improvement in the Fund's forecasts, particularly in the year-ahead ones and for middle-income countries~\cite{an2019forecasts}.

\begin{table}[t]
\centering\footnotesize
\caption{Error by episode at one quarter, error on the first targets of 2026 by horizon $h$ in quarters, and error of the annual change, in percentage points (pp). Bold marks the lowest error in each row.}
\label{tab:rd-episodes}
\vspace{4pt}
\setlength{\tabcolsep}{3.5pt}
\begin{tabular}{@{}lrrrrrrrrrr@{}}
\toprule
Period & Econ. & Cells & PSANH & SARIMA & Boost. & Local & Ridge & LSTNet & Naive & Persist. \\
\midrule
Great Recession, 2008--09 & 22 & 168 & \textbf{0.469} & 0.515$^{*}$ & -- & 0.547 & 0.563$^{*}$ & 0.576$^{*}$ & 1.205$^{*}$ & 0.651$^{*}$ \\
Debt crisis, 2011--13 & 24 & 264 & 0.419 & 0.445$^{*}$ & -- & \textbf{0.415} & 0.478 & 0.497$^{*}$ & 1.078$^{*}$ & 0.637$^{*}$ \\
Calm, 2014--19 & 28 & 612 & \textbf{0.344} & 0.401$^{*}$ & -- & 0.413$^{*}$ & 0.456$^{*}$ & 0.397$^{*}$ & 0.839$^{*}$ & 0.616$^{*}$ \\
Pandemic, 2020--21 & 24 & 173 & \textbf{0.698} & 0.819$^{*}$ & -- & 0.708 & 0.780$^{*}$ & 0.752$^{*}$ & 1.328$^{*}$ & 0.819$^{*}$ \\
Held-out, 2023--25 & 28 & 324 & \textbf{0.296} & 0.328$^{*}$ & -- & 0.357$^{*}$ & 0.360$^{*}$ & 0.363$^{*}$ & 0.535$^{*}$ & 0.442$^{*}$ \\
\midrule
Targets of 2026, $h=1$ & 27 & 73 & \textbf{0.306} & 0.347 & 0.329 & 0.372 & 0.382 & 0.373 & 0.410 & 0.482 \\
Targets of 2026, $h=2$ & 26 & 46 & \textbf{0.333} & 0.383 & 0.370 & 0.469 & 0.368 & 0.361 & 0.407 & 0.480 \\
Targets of 2026, $h=3$ & 20 & 20 & 0.376 & 0.406 & 0.392 & 0.464 & \textbf{0.292} & 0.361 & 0.326 & 0.354 \\
\midrule
Annual change, 2023--25 & 27 & 81 & \textbf{0.320} & -- & -- & 0.414$^{*}$ & 0.364 & 0.336 & 0.441$^{*}$ & 0.410$^{*}$ \\
\multicolumn{11}{@{}l}{\quad Projections of the International Monetary Fund: April 0.418$^{*}$, October of the year before 0.457$^{*}$} \\
\bottomrule
\end{tabular}
\par\smallskip\raggedright\textit{Note:} Errors are on the cells common to the listed forecasters. $^{*}$~PSANH is significantly better than the forecaster of that column: the 95\% interval over economies of their paired difference excludes zero (0.05 level, uncorrected; not computed for 2026). Boost.\ is gradient boosting. A dash: not compared.
\end{table}

\subsection{Limitations}\label{sec:limitations}
Although PSANH has the lowest mean absolute error of the eight forecasters on the held-out years in both views, several limitations must be acknowledged, and they open avenues for future research.
The design of PSANH was chosen by its path error on the origins of 2012 to 2018, which precede the held-out years, but the choice was settled with the results of 2023 to 2025 and of 2026 Q1 to Q3 known. Those quarters compare the eight forecasters under one rule and are not an independent test of PSANH; tests of superior predictive ability check for such data snooping~\cite{petropoulos2022forecasting} and were not run. Averaging with the seasonal model lowers the error, as combined forecasts generally do, but pooled LSTNet averaged in the same way is not separated from PSANH (Table~\ref{tab:rd-mae}), so the gain on 2023 to 2025 cannot be assigned to its network. The comparison on those years is between whole forecasters, the choice a user faces; the separate contributions of the group embedding, the pandemic weight and the scaling by economy were not measured there, so no part of the gain is credited to any one of them.

Giving the flagged pandemic quarters one shared weight keeps those observations in training at a reduced influence, but one weight for all economies cannot register one hit harder than the rest, so no accuracy in a single economy is credited to it; standard models rapidly lost forecasting accuracy during the pandemic in work on nowcasting~\cite{barbaglia2022nowcasting}. Choosing the epoch count anew in each fold keeps later data out of the choice, but in the fold of 2021 rounding alone can change it and move single forecasts, so those forecasts are read only as an average.
The panel is one download of revised figures, reproducible but silent about data as first released, so the errors reported here are not evidence of accuracy in real time. Real-time vintages, taken up below, would cover revisions. The gains refer to 2023 to 2025, since the targets of 2026 are few and at three quarters PSANH had only the fifth lowest error there, 0.376~pp against 0.292~pp for the ridge (Table~\ref{tab:rd-episodes}). Resampling whole target quarters keeps the economies of one quarter together but treats quarters as independent, which may give intervals that are too narrow under serial dependence~\cite{kunsch1989bootstrap}. The paired tests avoid that assumption by taking one mean per economy, yet they rest on 28 economies and treat them as independent, although these share shocks and one pooled model, so the $p$-values may be too small. The differences from SARIMA and gradient boosting do not reach the 5\% level. The readings by episode and against the projections of the International Monetary Fund, which leave room for improvement~\cite{an2019forecasts}, widen the evidence beyond the held-out comparison. Several episodes fall in the folds of 2012 to 2022, which served to develop PSANH, so its errors there are optimistic. Against the Fund, PSANH reads revised data and starts later than the October projection, both in its favour, while the April one may use early news of the year.

The conformal intervals keep every earlier residual, so a large shock such as the pandemic stays in the calibration, but over the panel they over-covered on 2023 to 2025, more so at the horizons beyond one quarter, so over all horizons they are calibrated in one of the four groups only. A procedure that adapts to the size and type of the shift~\cite{gibbs2022distributionshift} would trade this fixed calibration for a moving one.

An objective coverage rule on the test years fixed the European and Balkan cohort, plus Montenegro and North Macedonia; the results do not extend to economies left out, some covered by a flow-based study~\cite{barnichon2016forecasting}. The geographic groups use no forecast error, yet the Latin American labour markets reviewed in Section~\ref{sec:related-work} differ in unemployment and informality, so another grouping could change the group results. Survey inputs keep one definition across economies, but none measures output, so no share can be read as the effect of aggregate demand. GDP growth is not an input; it would be of interest, but its available quarterly series come from two sources, seasonally adjusted in one and not in the other, and miss one economy.

The post-hoc lenses rest on exact Shapley values, which prove the arithmetic of the shares, and on phase planes fitted through 2022 outside PSANH, which keeps the held-out years out of the fit; yet the deletion test covers PSANH's use of the groups and not the economy, and Shapley values can mislead about feature importance~\cite{huang2023shapley}. An attribution also depends on the value given to a masked series, in the seasonal model its past mean. It is less reliable where a series has moved far from that mean, the likely reason why two large contributions offset each other in North Macedonia. The shares therefore describe the forecasts, the clusters of the local biplot group attributions and not economies, and the planes describe observed series and not PSANH. In the phase planes only rotation is distinguished from smoothing, a finding that rests on the European economies, and three of the four lose it when quarter-of-year means are removed instead of averaging over four quarters (Section~\ref{sec:rd-lenses}); they are therefore read as rotation of averaged series and not as a port-Hamiltonian system.

PSANH's error grows along the path and peaks at four quarters (0.488~pp, against 0.490~pp for the ridge; Table~\ref{tab:rd-mae}), where the seasonal shift of its network cancels. Its largest path errors are those of Montenegro, Colombia and Finland, and in each a baseline did better: pooled LSTNet in Montenegro (0.619 against 0.991~pp) and gradient boosting in Colombia (0.683 against 0.837~pp) and Finland (0.543 against 0.768~pp; Table~\ref{tab:rd-economies}).
The vintage and calibration limits above could be addressed together by estimating PSANH jointly with a model of data revisions; for a vector autoregression, such joint estimation generally improved density forecasts, most clearly for the United States~\cite{clements2022bvar}.

GDP growth could enter PSANH through series that match the panel and respect publication lags, since Okun's law, the link between output and unemployment, is a strong and fairly stable relation in most advanced economies studied~\cite{ball2017okun}. Grouping economies by labour-market traits is a further direction for the limit of the geographic groups, since work simulating Latin American labour markets stresses country-specific parameters~\cite{aristizabal2024arepas}.

\section{Conclusions}\label{sec:conclusions}

This work introduced PSANH, a forecaster for quarterly changes in unemployment. The seasonal profile of each economy takes data-driven starting levels from its own training series. A pooled hybrid forecaster then averages a network that learns from all the economies with a seasonal model of each one. Beside the forecast, post-hoc economic lenses decompose it by input group and describe the rotation and damping of observed labour-market cycles. Group-conditional conformal prediction takes the interval widths from earlier errors by horizon and group, and a band covers the whole path. None of these readings imposes a Hamiltonian structure on PSANH.

On 2023 to 2025, PSANH reached the smallest mean absolute error among eight forecasters, both at one quarter and over the whole path, where it was 0.399 percentage points. Over the path it was separated from five of the seven others, pooled LSTNet and the ridge among them, and not from SARIMA or gradient boosting; its mean error was also lower than that of its network alone in both views, and that difference was separated at one quarter only. The seasonal profiles learned by PSANH agreed across its three seeds, with correlations above the 0.9 threshold under either start. Starting them from the training data lowered the path error on 2012 to 2022, while on 2023 to 2025 the difference had the same sign and its intervals include zero. The 90\% intervals covered 97.6\% of the outcomes over all horizons, and the band held the four outcomes of nearly every path. Both therefore erred on the conservative side, the intervals least at one quarter, and the Balkans had the widest intervals.

The lenses show what stands behind a forecast. Exact group Shapley attribution splits it into a baseline and the contributions of its input groups, and the group ranked first moved the forecast 7.29 times as much as another one at one quarter. Without the average, PSANH's network had the highest ratio of the four pooled forecasters, separated by economy from pooled LSTNet and gradient boosting and not from the ridge; once all were averaged with the seasonal model, the ridge had the highest. Apart from country identity, unemployment by education and worker flows lead the attributions of the network in almost every economy, and a local biplot grouped the paths by the same inputs, without an established agreement with the regions. The Hamiltonian-based phase planes add a view of the observed labour-market cycles: smoothing alone did not reproduce the rotation of four-quarter averages, a finding that rests on the European economies, and none of the three planes tested was found to correlate with what PSANH attributes or forecasts.
For those who must justify an unemployment projection to others, the exact split of each forecast lets them state how much of the number is assigned to each input group and how much to a baseline that no group receives. Those shares describe the forecast, not causes of unemployment, and the phase planes add the direction in which the observed labour-market series turn.

One extension would evaluate PSANH on unemployment series as first released and as revised, using a joint model of revisions to account for uncertainty in the reported rates~\cite{clements2022bvar}. A second would update conformal intervals as forecast errors arrive and compare coverage and interval width by horizon and group under sequential recalibration~\cite{gibbs2021adaptive}. These tests would clarify how to use the forecasts and their intervals in real time as data are released and revised.

\bigskip

\textbf{Author Contributions (CRediT):} Conceptualization, D.A.M.-C. and A.M.\'{A}.-M.; methodology, G.M.-S. and A.M.\'{A}.-M.; software, D.A.M.-C. and G.M.-S.; validation, G.M.-S.; formal analysis, G.M.-S.; investigation, D.A.M.-C.; resources, A.M.\'{A}.-M.; data curation, D.A.M.-C.; writing - original draft, D.A.M.-C. and G.M.-S.; writing - review and editing, G.M.-S. and A.M.\'{A}.-M.; visualization, D.A.M.-C.; supervision, A.M.\'{A}.-M.; project administration, A.M.\'{A}.-M. All authors have read and agreed to the published version of the manuscript.

\textbf{Funding:} This work was funded by Universidad Nacional de Colombia under grant code Hermes 68557, through the project ``\foreignlanguage{spanish}{Apropiación de ecosistemas de agentes inteligentes autónomos para el desarrollo de software con IA}'' (\foreignlanguage{spanish}{Semillero de Investigación en Ciencia de Datos e Inteligencia Artificial, convocatoria de semilleros de investigación, Universidad Nacional de Colombia, Sede Manizales, 2026}).

\textbf{Data Availability Statement.} The ILOSTAT (CC BY 4.0) and Eurostat data are public at \url{https://github.com/amalvarezme/hamiltonianEconomia/tree/ec84d4640b684625c37666adc53b4f289c8439fd/datasets/mixed-panel} (accessed 18 December 2026), and the labour-force counts that turn errors into persons are part of that download. The ILOSTAT informal employment series that the informality plane uses lies outside it, in \path{datasets/colombia-contrast-panel/raw/ilostat} of the same repository (retrieved 14 December 2026), with its hash in \path{datasets/colombia-contrast-panel/raw/manifest.json} at commit \nolinkurl{ec84d464}. The projections of the International Monetary Fund are series LUR of the World Economic Outlook, read through DBnomics on 23 December 2026 (UTC); their redistribution terms were not checked, so the raw files are not redistributed.

\textbf{Code Availability.} PSANH, its comparators, the held-out evaluation and the scripts of the figures: \url{https://github.com/amalvarezme/unemployment-forecast} (commit \nolinkurl{749e2618fd37424b600cfd52aa66ec1618b6481c}); the network's modules, the panel builder and the choice of the configuration: \url{https://github.com/amalvarezme/hamiltonianEconomia} (folders datasets/mixed-panel and datasets/path-pilot, commit \nolinkurl{d90028e1ff4152bae64736477b7c80b806ea1fd1}); both public as of 24 December 2026. The first repository runs inside a copy of the second, as its README explains, and holds the forecasts, attributions and tests behind the results tables, except those that use forecasts on the origins of 2012 to 2022, namely the checks on those origins in Section~\ref{sec:rd-accuracy}, Table~\ref{tab:rd-seasonal}, the calibration of Table~\ref{tab:rd-coverage} and the episodes of Table~\ref{tab:rd-episodes}, which also read datasets/path-pilot of the second. Refitting the held-out years or recomputing their summaries also needs the experiment plans, which are in neither repository and are available from the authors on request.

\textbf{Institutional Review Board Statement.} Not applicable; the study uses only public aggregate labour-market statistics (ILOSTAT and Eurostat) and involves no human participants, no animals and no personal data, so no ethics approval was required.

\textbf{Conflicts of Interest.} The authors declare no conflicts of interest.
\section*{Declaration of generative AI and AI-assisted technologies in the manuscript preparation process}
During the preparation of this work, the authors used AI agents orchestrated by the papersmith framework~\cite{perezrosero2026papersmith} (version 0.92.14, \url{https://github.com/LIAUNAL/papersmith-ai}), run in Claude Code with Claude Opus 5.5 and 5.6 and Claude Sonnet 5.5 and 5.6, and in Codex with GPT-6.2 Sol and Astra 6.3, to screen and ingest the literature, deliberate the proposal and the experimental protocol, implement, review and run the experiments, and draft and audit the sections of the manuscript. After using papersmith, the authors reviewed and edited all generated content at its approval gates and take full responsibility for the content of the published article.

\bibliographystyle{unsrtnat}
\bibliography{refs}
\end{document}